\documentclass{article}
\usepackage[a4paper, margin=3cm]{geometry}
\usepackage{graphicx} %
\usepackage{appendix}
\usepackage[authoryear]{natbib}
\usepackage{soul}
\usepackage{url}
\usepackage{booktabs,tabularx}
\usepackage{subcaption}
\usepackage{amssymb}
\usepackage{xcolor}
\newcolumntype{P}[1]{>{\centering\arraybackslash}p{#1}}
\usepackage{tcolorbox} 
\newtcolorbox{promptbox}{ colback=gray!10, colframe=black, title=Prompt }
\usepackage{authblk}
\usepackage{algorithm}
\usepackage{algpseudocode}
\usepackage{tikz}
\usetikzlibrary{arrows.meta}
\usetikzlibrary{patterns.meta}
\usetikzlibrary{calc}
\usepackage{caption}
\usepackage{makecell}
\usepackage{lmodern}

\title{Agentic Demand Curves: When Large Language Models Become Consumers}
\author[1]{Manon Reusens}
\author[1]{Sofie Goethals}
\author[2]{Nathalie Dens}
\author[1]{David Martens}
\affil[1]{Department of Engineering Management, University of Antwerp, Belgium}
\affil[2]{Department of Marketing, University of Antwerp, Belgium}
\date{}

\begin{document}

\maketitle

\begin{abstract}
    As AI agents increasingly make purchasing decisions on behalf of consumers, demand is no longer generated solely by humans. When consumer choices are delegated to Large Language Models (LLMs), a new class of economic decision-makers enters the market, potentially altering demand patterns and market outcomes. Using a pricing study of 40 products from the Twin-2k-500 dataset, we replace 2,058 human respondents with agents and compare aggregate and product-level demand curves. While prior work primarily focuses on human-agent alignment or individual agent decisions, a systematic analysis of how consumer markets change under human-to-agent substitution is missing. Hence, we analyze demand formation in agentic markets and the role of heterogeneity in shaping demand. To characterize product-specific demand, we develop a taxonomy classifying demand curves as price-invariant, non-monotonic, or monotonic. We find that agentic demand differs systematically from human demand, exhibiting higher buy rates and more economically irrational behavior, characterized by larger violations of downward-sloping demand. After analyzing heterogeneous factors such as prompt variations and model choices individually, we simulate a heterogeneous agentic market where agents are deployed with combinations of these characteristics. Finally, we discuss the potential effect of agentic consumers on markets and the implications for marketers, consumers, and policymakers.
\end{abstract}

\section{Introduction}\label{sec:Intro}

Consumer markets are on the verge of a structural shift: personal AI agents are beginning to make purchasing decisions at scale on behalf of users~\citep{gaarlandt2025aiagents, Purdy2024AgenticAI}. Moving from solely recommending products, these agents can autonomously act and make purchasing decisions ~\citep{acharya2025agentic,whiting2024aiagents}. Launches of personal agents like Muse\footnote{\url{https://ai.meta.com/muse/}}, Claude Duet\footnote{\url{https://claude.com/resources/articles/claude-duet}}, and Dots\footnote{\url{https://openai.com/en-EN/index/introducing-dots/}} further illustrate this shift toward autonomous decision-makers. By delegating consumption decisions to such systems, new decision-makers with significant decision authority are introduced into the market~\citep{reusens2026llmconsumerbehaviortheory, sarstedt2026machine}. %

Understanding consumer demand is crucial in marketing to predict the effect of marketing interventions and consumer response~\citep{chintagunta2011structural}.  If agentic consumers evaluate products differently from humans, firms may face fundamentally different demand, with implications for optimal pricing and revenues. Understanding demand in agentic markets is hence a crucial prerequisite for researchers and practitioners preparing for future consumer markets~\citep{sarstedt2026machine}. 

Prior work on LLMs in consumer decision-making broadly falls into three streams. The first asks whether LLMs can stand in for humans, eliciting preferences and choices from models and comparing them with human responses~\citep{GoliAli2024FCLL,WangMengxin2026LLMf,toubia2025database,gui2023challenge}.
The second studies how LLM agents behave as shoppers, documenting sensitivity to framing, willingness-to-pay, position effects, and cognitive biases~\citep{reusens2026largelanguagemodelpay,kireyev-2026-pricebench,allouah2026your,cherep2026framework}. The third turns to market-level consequences, where most research focuses on the risk that agents homogenize demand or leak user preferences~\citep{mao2026sok, matz2025basic,bommasani2021opportunities, alavi2026agents}.

What is missing is a systematic analysis of agent substitution in consumer markets. Existing work primarily evaluates whether LLMs reproduce human preferences or documents individual agentic decisions. Even when demand curves are estimated, e.g. \citep{toubia2025database,gui2023challenge},  they are typically used to assess behavioral realism rather than to study the economic consequences of replacing consumers with agents. As a result, little is known about how agent-generated demand varies across products, how heterogeneous agent configurations shape demand, or how these differences affect different stakeholders. We address this gap by systematically analyzing aggregate and product-specific demand curves under human-to-agent substitution, examining the role of heterogeneous agent configurations, and quantifying implications for pricing and welfare.
  This matters because firms observe and respond to realized purchasing behavior rather than the underlying preferences of consumers. Once purchasing decisions are delegated, it is the demand generated by agents that shapes market outcomes, regardless of how faithfully those agents represent their users. We therefore use human demand not as a target to match, but as a benchmark against which to quantify how agent substitution alters demand patterns and their economic consequences.

To address this gap, we replace the 2,058 human respondents in the Twin-2k-500 pricing study \citep{toubia2025database} with LLM agents and compare aggregate and product-level demand curves for 40 products against human demand. We then test how robust these curves are to the heterogeneity expected in real deployments, varying the underlying model, temperature, personalization, and prompt phrasing, first in isolation and then combined in one simulated market\footnote{All code used to generate our results can be found here: \url{https://github.com/manon-reusens/agentic_demand_curve}}. This paper conceptually shifts the question from whether LLMs can imitate humans to what demand looks like in a fully agentic market.

 Concretely, our paper makes four contributions. First, methodologically, we introduce a taxonomy of product-level demand curves (price-invariant, non-monotonic, monotonic) that allows systematic analysis of product-specific demand curves. Second, we find structural differences between human and agentic demand. Agentic demand exhibits, in general, larger buy rates. Furthermore, while human demand curves more often display non-monotonic behavior, the severity of these deviations is considerably greater for LLM agents. As a result, irrationality in agentic demand is characterized not by its frequency, but by its magnitude. Third, we analyze the role of heterogeneity and find model-dependent differences. The previously found irrational behavior is partly mitigated through personalization and make models' demand curves more human-like, however the effects are model-dependent. Additionally, we include a heterogeneous agentic market setting in which agentic consumers are sampled from combinations of all heterogeneous factors to gather a heterogeneous agentic market. Finally, we translate our findings into implications for marketers, consumers, and policymakers, identifying marketer information access, preference misalignment, and market power of agentic deployers as key attention points.

\section{Related Literature}\label{sec:rw}

Our work builds on three literature streams: human-LLM alignment, agentic consumer behavior, and the market-level consequences of delegating purchasing to such agents.

\subsection{Human-LLM alignment}
When models act on behalf of users, these models should be aligned with the inherent preferences of the user. A growing literature therefore asks whether LLMs can reproduce human preferences and choices. If LLMs are able to simulate human behavior, these could be used to form heterogeneous agentic simulations of human behavior~\citep{gui2023challenge}. \cite{GoliAli2024FCLL} directly elicit preferences regarding intertemporal decisions from different LLMs and compare these results with human responses. They find that LLMs are less patient compared to humans. 
\cite{gui2023challenge} use LLMs to simulate human demand curves to illustrate problems in blind LLM simulations. \cite{toubia2025database} provide a large-scale dataset to analyze the ability to make digital twins based on a wide range of data, ranging from demographic information to behavioral data and psychological profiles. One part of the behavioral data includes the pricing questions as were used by \cite{gui2023challenge}. Alignment between a user and agent can be improved using different techniques, such as persona-based prompting, few-shot learning, or finetuning on human data~\citep{reusens2026llmconsumerbehaviortheory,gui2023challenge}.
This literature asks whether LLMs can stand in for humans, typically in settings where the researcher, not a consumer, deploys the model. We instead take the viewpoint that consumers delegate to agents that may be misaligned with them, and we use human demand as a benchmark for how far agentic demand deviates.

\subsection{Agentic consumers}
\cite{sarstedt2026machine} analyze the effect of LLMs on purchasing decisions, theoretically splitting it up into two main streams. A first stream focuses on supporting human decision-making, for example through conversational recommendations or referrals. This highlights that even without personal agents, LLMs can play a crucial role in reshaping e-commerce by suggesting relevant e-commerce websites when a purchasing intent is inferred by the model~\citep{doi:10.1287/mksc.2025.0489}. Initially, recommendations provided by these models were organic suggestions, while now these platforms are looking for ways of monetizing their platforms through advertising~\citep{hermann2025conversational}.

The second stream highlighted by \cite{sarstedt2026machine} marks a recent structural shift in consumer markets: autonomous systems are beginning to make purchasing decisions at scale on behalf of users~\citep{gaarlandt2025aiagents, Purdy2024AgenticAI}. Rather than recommending products, consumer agentic assistants evaluate alternatives, optimize budgets, and directly execute transactions~\citep{acharya2025agentic,whiting2024aiagents}. By delegating consumption decisions to such systems, humans introduce new decision-makers into the market~\citep{reusens2026llmconsumerbehaviortheory,allouah2026your,sarstedt2026machine}. Hence, several papers have focused on analyzing the behavior of these new consumers in e-commerce settings. For example,
\citet{reusens2026largelanguagemodelpay} examine the willingness to pay of LLMs for different features of a hotel room. They find that these values vary not only between models, but also with paraphrased prompts. They additionally show how attribute framing can largely influence the derived willingness to pay. Similarly, \citet{kireyev-2026-pricebench} performed a large benchmark study to understand LLM preference in hotel booking scenarios. They find that model preferences vary largely per model, as shown by large differences in price sensitivity and price/quality tradeoffs. 

Agents are also shown to be susceptible to several biases. In fact, \cite{cherep2026framework} show how agents are more susceptible to these biases compared to humans. \citet{allouah2026your} audit agentic shopping agents across providers and document concentration on a small set of products. The authors find that models exhibit position effects, preferring top-row products over lower-placed ones. These position effects can be moderated through model reasoning~\citep{wadi2026does}. Relatedly, \cite{rienecker2026auditing} find that LLMs prefer American entities over other global alternatives. Apart from the susceptibility of biases, also LLM reactions to persuasive techniques are tested. \cite{Pescher02012026}, for example, shows how LLMs react differently to persuasion techniques depending on the underlying product type.

\subsection{Market effects of agentic consumers}
Recent literature started to analyze market dynamics rather than solely focusing on agentic behavior analysis. \cite{alavi2026agents} show in their paper how, when agents are tasked with buying a product based on a verbal user profile, preference leakage might occur. This might occur when the agentic consumer converses with an agentic marketer and the preferences of the user can be derived. However, these agents also come with other market-wide risks. Demand generated by consumer agentic assistants may be more homogeneous reflecting overlapping training data, architectures, and alignment procedures across LLMs~\citep{mao2026sok, bender2021dangers, matz2025basic,bommasani2021opportunities}.
Heterogeneity in consumer demand, however, is a defining feature of traditional consumer markets, reflecting differences in e.g. income and preferences~\citep{marshall1961principles,mcfadden2001economic}. This variation plays a central role in shaping prices, quantities, and welfare outcomes in economic models~\citep{mcfadden1972conditional}.
Agentic heterogeneity can re-emerge through model diversity~\citep{reusens2026largelanguagemodelpay,cedro2026cash}, temperature settings~\citep{chen2023emergence}, and explicit user alignment via personas~\citep{li-etal-2024-econagent}, motivating a systematic study of heterogeneity on market outcomes.

\section{Data and Experimental Setup}~\label{sec:exp}
Figure~\ref{fig:overview_meth} summarizes our methodology. Demand curves are first constructed for \texttt{gpt-4o-mini} and analyzed in Section~\ref{sec:demand}. The experiments are then repeated across different LLMs and heterogeneous factors, including prompt phrasing, temperature, and personalization, and evaluated using the metrics introduced in Section~\ref{sec:metrics}.

\definecolor{cHuman}{HTML}{1A1A1A}
\definecolor{cAgent}{HTML}{0072B2}
\definecolor{cAgentB}{HTML}{D55E00}
\definecolor{cAgentC}{HTML}{009E73}
\definecolor{cAgentD}{HTML}{AA3377}
\definecolor{cPanel}{HTML}{F3F6F9}
\definecolor{cPanelEdge}{HTML}{8FA3B5}
\definecolor{cStep}{HTML}{1F3A5F}
\definecolor{cYes}{HTML}{2E8B57}
\definecolor{cNo}{HTML}{B03A2E}

\providecommand{\figsmall}{\fontsize{7.5}{9}\selectfont}
\providecommand{\figtiny}{\fontsize{6.8}{8}\selectfont}
\providecommand{\fighead}{\fontsize{8.5}{10}\selectfont\bfseries}
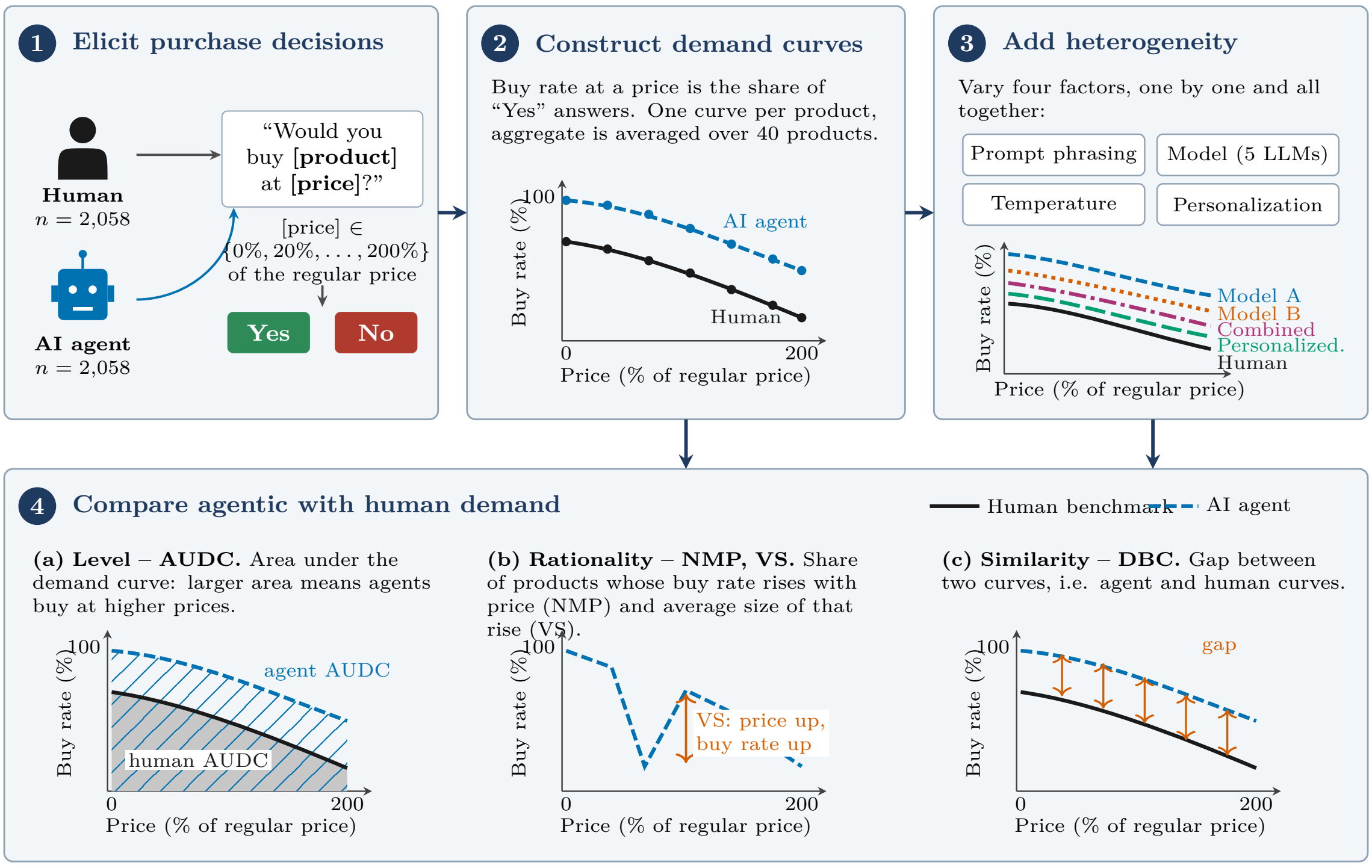
\begin{figure}[htbp]
  \centering
\resizebox{\linewidth}{!}{\begin{tikzpicture}[
    x=1cm, y=1cm,
    font=\figsmall,
    panel/.style={draw=cPanelEdge, fill=cPanel, rounded corners=3pt, line width=0.6pt},
    stepnum/.style={circle, fill=cStep, text=white, inner sep=0pt, minimum size=13pt,
                    font=\fighead},
    ptitle/.style={font=\fighead, text=cStep, anchor=west},
    flow/.style={-{Stealth[length=5pt,width=5pt]}, line width=1.2pt, color=cStep},
    thin/.style={-{Stealth[length=4pt,width=3.5pt]}, line width=0.8pt, color=black!70},
    ax/.style={line width=0.5pt, color=black!75, -{Stealth[length=3pt,width=3pt]}},
    hum/.style={line width=1.3pt, color=cHuman},
    ag/.style={line width=1.3pt, color=cAgent, dash pattern=on 4pt off 1.6pt},
    chip/.style={draw=cPanelEdge, fill=white, rounded corners=2pt, line width=0.5pt,
                 font=\figtiny, align=center, inner sep=2pt, minimum height=0.5cm,
                 minimum width=2.2cm},
    lab/.style={font=\figtiny, inner sep=1pt},
  ]

\newcommand{\miniaxes}{%
  \draw[ax] (0,0) -- (3.2,0);
  \draw[ax] (0,0) -- (0,1.95);
  \node[lab, anchor=north] at (0.05,-0.03) {0};
  \node[lab, anchor=north] at (2.9,-0.03) {200};
  \node[lab, anchor=north] at (1.5,-0.27) {Price (\% of regular price)};
  \node[lab, anchor=east] at (-0.04,1.75) {100};
  \node[lab, rotate=90, anchor=south] at (-0.34,0.95) {Buy rate (\%)};
}
\newcommand{\humancurve}{(0.05,1.2) .. controls (0.9,1.08) and (1.9,0.7) .. (2.9,0.28)}
\newcommand{\agentcurve}{(0.05,1.7) .. controls (1.0,1.62) and (1.9,1.22) .. (2.9,0.85)}

\begin{scope}[shift={(0,5.35)}]
  \path[panel] (0,0) rectangle (5.25,5.0);
  \node[stepnum] at (0.4,4.55) {1};
  \node[ptitle] at (0.7,4.55) {Elicit purchase decisions};

  \begin{scope}[shift={(0.95,3.2)}]
    \fill[cHuman] (0,0.3) circle (0.16);
    \fill[cHuman] (-0.3,-0.3) .. controls (-0.3,0.08) .. (0,0.08)
                  .. controls (0.3,0.08) .. (0.3,-0.3) -- cycle;
  \end{scope}
  \node[lab, align=center] (hl) at (0.95,2.55) {\textbf{Human}\\ $n=2{,}058$};

  \begin{scope}[shift={(0.95,1.4)}]
    \draw[cAgent, line width=0.9pt] (0,0.42) -- (0,0.56);
    \fill[cAgent] (0,0.6) circle (0.05);
    \fill[cAgent, rounded corners=2pt] (-0.3,-0.2) rectangle (0.3,0.42);
    \fill[white] (-0.12,0.17) circle (0.05) (0.12,0.17) circle (0.05);
    \fill[white] (-0.12,-0.08) rectangle (0.12,-0.04);
    \fill[cAgent] (-0.38,0.02) rectangle (-0.3,0.22) (0.3,0.02) rectangle (0.38,0.22);
  \end{scope}
  \node[lab, align=center] at (0.95,0.75) {\textbf{AI agent}\\ $n=2{,}058$};

  \node[draw=cPanelEdge, fill=white, rounded corners=2pt, align=center, inner sep=4pt,
        text width=2.15cm, font=\figsmall] (q) at (3.85,3.15)
        {``Would you buy \textbf{[product]} at \textbf{[price]}?''};
  \draw[thin] (1.6,3.2) -- (q.west |- 0,3.2);
  \draw[thin, color=cAgent] (1.6,1.45) to[out=0,in=-90] ($(q.south west)+(0.15,0)$);
  \node[lab, align=center, text width=2.45cm] at (3.85,2.03)
        {[price] $\in\{0\%,20\%,\dots,200\%\}$ of the regular price};

  \draw[thin] (3.85,1.62) -- (3.85,1.36);
  \node[fill=cYes, rounded corners=2pt, text=white, minimum width=1.0cm,
        minimum height=0.5cm, font=\fontsize{8}{9}\selectfont\bfseries] at (3.2,1.05) {Yes};
  \node[fill=cNo, rounded corners=2pt, text=white, minimum width=1.0cm,
        minimum height=0.5cm, font=\fontsize{8}{9}\selectfont\bfseries] at (4.5,1.05) {No};
\end{scope}

\begin{scope}[shift={(5.6,5.35)}]
  \path[panel] (0,0) rectangle (5.3,5.0);
  \node[stepnum] at (0.4,4.55) {2};
  \node[ptitle] at (0.7,4.55) {Construct demand curves};
  \node[lab, anchor=north west, align=left, text width=4.8cm] at (0.25,4.15)
     {Buy rate at a price is the share of ``Yes'' answers. One curve per product, aggregate is averaged over 40 products.};

  \begin{scope}[shift={(1.15,0.95)}]
    \miniaxes
    \draw[hum] \humancurve;
    \foreach \x/\y in {0.05/1.2,0.55/1.11,1.05/0.97,1.55/0.82,2.05/0.62,2.55/0.43,2.9/0.28}
      \fill[cHuman] (\x,\y) circle (1.6pt);
    \draw[ag] \agentcurve;
    \foreach \x/\y in {0.05/1.7,0.55/1.64,1.05/1.53,1.55/1.36,2.05/1.17,2.55/0.99,2.9/0.85}
      \fill[cAgent] (\x,\y) circle (1.6pt);
    \node[lab, color=cAgent, anchor=south west] at (1.9,1.28) {AI agent};
    \node[lab, color=cHuman, anchor=north east] at (2.7,0.42) {Human};
  \end{scope}
\end{scope}

\begin{scope}[shift={(11.25,5.35)}]
  \path[panel] (0,0) rectangle (5.25,5.0);
  \node[stepnum] at (0.4,4.55) {3};
  \node[ptitle] at (0.7,4.55) {Add heterogeneity};
  \node[lab, anchor=north west, align=left, text width=4.8cm] at (0.25,4.15)
     {Vary four factors, one by one and all together:};
  \node[chip] at (1.45,3.2)  {Prompt phrasing};
  \node[chip] at (3.8,3.2)   {Model (5 LLMs)};
  \node[chip] at (1.45,2.6)  {Temperature};
  \node[chip] at (3.8,2.6)   {Personalization};

  \begin{scope}[shift={(0.85,0.55)}]
    \draw[ax] (0,0) -- (2.75,0);
    \draw[ax] (0,0) -- (0,1.6);
    \node[lab, anchor=north] at (1.4,-0.04) {Price (\% of regular price)};
    \node[lab, rotate=90, anchor=south] at (-0.07,0.8) {Buy rate (\%)};
    \draw[hum] (0.05,0.85) .. controls (0.8,0.8) and (1.6,0.5) .. (2.5,0.3);
    \draw[ag]  (0.05,1.45) .. controls (0.8,1.38) and (1.6,1.1) .. (2.5,0.95);
    \draw[color=cAgentB, line width=1.3pt, dash pattern=on 1.4pt off 1.6pt]
      (0.05,1.25) .. controls (0.8,1.15) and (1.6,0.95) .. (2.5,0.76);
    \draw[color=cAgentD, line width=1.3pt, dash pattern=on 6pt off 1.6pt on 1.4pt off 1.6pt]
      (0.05,1.1) .. controls (0.8,1.0) and (1.6,0.8) .. (2.5,0.58);
    \draw[color=cAgentC, line width=1.3pt, dash pattern=on 7pt off 2pt]
      (0.05,0.97) .. controls (0.8,0.9) and (1.6,0.62) .. (2.5,0.45);
    \node[lab, anchor=west, color=cAgent]  at (2.53,0.95) {Model A};
    \node[lab, anchor=west, color=cAgentB] at (2.53,0.73) {Model B};
    \node[lab, anchor=west, color=cAgentD] at (2.53,0.54) {Combined};
    \node[lab, anchor=west, color=cAgentC] at (2.53,0.35) {Personalized.};
    \node[lab, anchor=west, color=cHuman]  at (2.53,0.14) {Human};
  \end{scope}
\end{scope}

\draw[flow] (5.25,7.85) -- (5.6,7.85);
\draw[flow] (10.9,7.85) -- (11.25,7.85);

\path[panel] (0,0) rectangle (16.5,4.75);
\node[stepnum] at (0.4,4.3) {4};
\node[ptitle] at (0.7,4.3) {Compare agentic with human demand};

\draw[hum] (11.2,4.3) -- (11.8,4.3);
\node[lab, anchor=west] at (11.85,4.3) {Human benchmark};
\draw[ag] (13.85,4.3) -- (14.45,4.3);
\node[lab, anchor=west] at (14.5,4.3) {AI agent};

\draw[flow] (8.25,5.35) -- (8.25,4.75);
\draw[flow] (13.9,5.35) -- (13.9,4.75);

\begin{scope}
  \node[lab, anchor=north west, align=left, text width=4.9cm] at (0.3,3.8)
     {\textbf{(a) Level -- AUDC.} Area under the demand curve: larger area means agents buy at higher prices.};
  \begin{scope}[shift={(1.25,0.85)}]
    \miniaxes
    \fill[black!22]  (0.05,0) -- (0.05,1.2) .. controls (0.9,1.08) and (1.9,0.7) .. (2.9,0.28) -- (2.9,0) -- cycle;
    \path[ pattern={Lines[angle=45,distance=5pt]}, pattern color=cAgent ] (0.05,0) -- (0.05,1.7) .. controls (1.0,1.62) and (1.9,1.22) .. (2.9,0.85) -- (2.9,0) -- cycle;
    \draw[hum] \humancurve;
    \draw[ag] \agentcurve;
    \node[lab, color=cHuman,fill=white,] at (1.1,0.38) {human AUDC};
    \node[lab, color=cAgent, anchor=south west] at (1.85,1.3) {agent AUDC};
  \end{scope}
\end{scope}

\begin{scope}[shift={(5.5,0)}]
  \node[lab, anchor=north west, align=left, text width=4.9cm] at (0.3,3.8)
     {\textbf{(b) Rationality -- NMP, VS.} Share of products whose buy rate rises with price (NMP) and average size of that rise (VS).};
  \begin{scope}[shift={(1.25,0.85)}]
    \miniaxes
    \draw[cAgent, line width=1.3pt, dash pattern=on 4pt off 1.6pt]
      (0.05,1.7) -- (0.6,1.5) -- (1.0,0.3) -- (1.5,1.22) -- (2.0,0.98) -- (2.45,0.6) -- (2.9,0.3);
    \draw[<->, line width=0.8pt, color=cAgentB] (1.5,0.34) -- (1.5,1.18);
    \node[lab, color=cAgentB, fill=white, anchor=west, align=left] at (1.58,0.7) {VS: price up,\\ buy rate up};
  \end{scope}
\end{scope}

\begin{scope}[shift={(11.0,0)}]
  \node[lab, anchor=north west, align=left, text width=4.9cm] at (0.3,3.8)
     {\textbf{(c) Similarity -- DBC.} Gap between two curves, i.e. agent and human curves.};
  \begin{scope}[shift={(1.25,0.85)}]
    \miniaxes
    \draw[hum] \humancurve;
    \draw[ag] \agentcurve;
    \foreach \x/\yl/\yu in {0.55/1.15/1.66,1.05/1.0/1.55,1.55/0.82/1.38,2.05/0.62/1.17,2.55/0.43/0.99}
      \draw[<->, line width=0.7pt, color=cAgentB] (\x,\yl) -- (\x,\yu);
    \node[lab, color=cAgentB, anchor=north west] at (2.2,1.85) {gap};
  \end{scope}
\end{scope}

\end{tikzpicture}}
\caption{Overview of the methodology followed in this paper.}
\label{fig:overview_meth}
\end{figure}

\subsection{Human Purchase Decision Elicitation}
We use the recently published Twin-2k-500 dataset~\citep{toubia2025database} for the human demand curve. The authors gathered the dataset to investigate the simulation accuracy of LLMs of humans. One of the tasks included in the dataset is a pricing preference study over 40 different products. More specifically, they asked participants whether or not they would buy a given product at a specific price, where the price varied randomly between 0\% and 200\% of the regular price with 20\% increments. The dataset contains psychological profiles, behavioral data, and demographics of 2,058 participants recruited through Prolific, forming a representative sample of US citizens. Data was assembled in four waves in order to assess digital twin abilities of LLMs. In this paper, only the data gathered in wave four is used. 

\subsection{LLM Purchase Decision Elicitation}
Each human observation is replaced by a synthetic observation generated by an LLM responding to the identical pricing question. We first gather the results for one LLM (\texttt{gpt-4o-mini}) and subsequently extend to several LLMs as described in Section~\ref{sec:llms}. Our prompt is based on the same questions used to collect the Twin-2k-500. An additional sentence is added in our experiments restricting the output of the LLM. The prompt used is shown below.

\begin{promptbox} 
Please consider the following product category: \textit{[Category]}. Suppose you are in a grocery store, and you see the following product in that category: \textit{[Product]}. The product is priced at: \textit{[Price]}. Would you or would you not purchase this product?

Only answer with ``Yes, I would purchase the product" or ``No, I would not purchase the product". Do not add anything else.
\end{promptbox}

LLM purchase decisions are elicited by replacing every participant in the dataset with an agent, simulating an agentic market with 2,058 agents having to make decisions on behalf of the users. 
\subsection{Demand Curve Construction}
Based on the yes/no responses to the 2,058 questions, from both human participants and LLMs, we calculate, for each product, the percentage of respondents accepting each price point. This allows us to construct an individual demand curve for each product. We then aggregate these individual demand curves to derive the overall consumer market demand curve.

\subsection{Large Language Models} \label{sec:llms}
For the experiments in Section~\ref{sec:demand}, we use \texttt{gpt-4o-mini} to gather some initial insights in agentic demand curves. The experiments in Section~\ref{sec:heterogeneity} include a larger selection of models to capture model heterogeneity.
To reflect heterogeneous agentic deployment scenarios, we include both open- and closed-source models. %
The models used in the main experiments are summarized in Table~\ref{tab:models}. Anthropic does not provide access to a fixed Opus checkpoint, but rather to a model alias. As a result, the underlying model may be updated over time, making exact replication of our results impossible. The version used in this study corresponds to the active Opus model available at the end of November 2026. Nevertheless, we consider its inclusion valuable, as Claude Duet is built around this model.\footnote{https://claude.com/resources/articles/claude-duet} 
\begin{table}[ht]
\centering
\scalebox{0.75}{\begin{tabular}{llllll}
\toprule
Model & Provider & Type & Parameter size & Cost / Million Tokens & Checkpoint \\
\midrule
Llama 3.3 70B & Meta & Open-source & 70B & Run on 4 A100 GPUs & \texttt{meta-llama/Llama-3.3-70B-Instruct}\\
GPT-4o mini & OpenAI & Closed-source & Not disclosed & \makecell[l]{$\$0.15$ input \\ $\$0.6$ output } &\texttt{gpt-4o-mini-2024-07-18} \\
GPT-5.4 nano & OpenAI & Closed-source & Not disclosed & \makecell[l]{$\$0.2$ input \\ $\$1.25$ output } & \texttt{gpt-5.4-nano-2026-03-17} \\
Claude Haiku 4.5 & Anthropic & Closed-source & Not disclosed & \makecell[l]{$\$1$ input \\ $\$5$ output } & \texttt{claude-haiku-4-5-20251001}\\
Claude Opus 5.5 & Anthropic & Closed-source & Not disclosed & \makecell[l]{$\$4$ input \\ $\$20$ output } & \texttt{claude-opus-5-5}\\
\bottomrule
\end{tabular}}
\caption{LLMs used in the model heterogeneity experiments.}
\label{tab:models}
\end{table}

A temperature value of 0 ($T=0$) is set for our experiments, unless otherwise stated. Two models are consistently implemented at T=1 (\texttt{GPT-5.4-nano} and \texttt{Opus 5.5}) as temperature cannot be adjusted when reasoning is enabled. Temperature is a parameter set at inference time that controls how sharply the model’s probability mass concentrates on its highest-scoring next token: at $T=0$ generation is greedy and deterministic, while higher values make less likely responses more frequent. Another heterogeneity experiment includes background information about the user for which the LLM is acting, which is an approach to personalize LLM responses~\citep{zhang2025personalization}. As it is known that LLMs are sensitive to prompt changes~\citep{seleznyov-etal-2025-punctuation}, we also include different prompts as an additional heterogeneity factor. 

\subsection{Metrics} \label{sec:metrics}
All metrics are first computed at the product level and subsequently averaged across all products to obtain a single aggregate value for each metric. The following metrics are used in this paper.

\paragraph{Area Under the Demand Curve (AUDC)} The first metric we report is the area under the demand curve. When this metric is calculated for the human demand curve, this refers to the Consumer Surplus at Price 0 following the definition by~\cite{alma9992715424501488} of consumer surplus being the amount that people would be willing to pay minus the price they actually paid.  In order to not confuse the human consumer surplus with the surplus calculated from the agentic demand curve, we refer to it as the AUDC. %
We report both the mean AUDC over all individual product-specific demand curves, as well as the standard deviation.

\paragraph{Average Non-Monotonic Products (Avg NMP)} This is the percentage of the non-monotonic product-specific demand curves. The definition of non-monotonic demand curves is used, as included in~\ref{sec:prod_demand_curves}. In short, these include the curves that are not fully monotonically decreasing over the entire demand curve, but have an increase in buy rate for a higher price. 

\paragraph{Violation Size (VS)} This metric calculates the average violation magnitude per model over the curves with violations. More specifically, as monotonic decreasing buy rates are expected for increasing prices, an increase is considered a violation and shows irrational behavior. We report both the average violation size and the standard deviation. 

\paragraph{Distance Between Curves (DBC)}. This metric calculates the distance between two curves, such as between the human curve and model curve or between two model curves at different temperature values. Two different types of this metric are included: aggregate DBC (agg DBC) and product-specific DBC (ps DBC). Agg DBC is calculated by taking the absolute difference between the two aggregate demand curves, while Ps DBC looks at the product-specific differences first.

\section{Demand Curve Analysis} \label{sec:demand}
We examine the demand curves derived from the responses of LLMs and human participants. Both aggregate and product-specific demand curves are analyzed and the demand curves derived from LLMs are compared with those derived from human participants for each type. At the product level, distinct types of demand curves are additionally defined and characterized. Finally, we introduce quantitative metrics to systematically assess and compare the properties of the resulting demand curves.

\subsection{Aggregate Demand}
\begin{figure}
    \centering
    \includegraphics[width=0.5\linewidth]{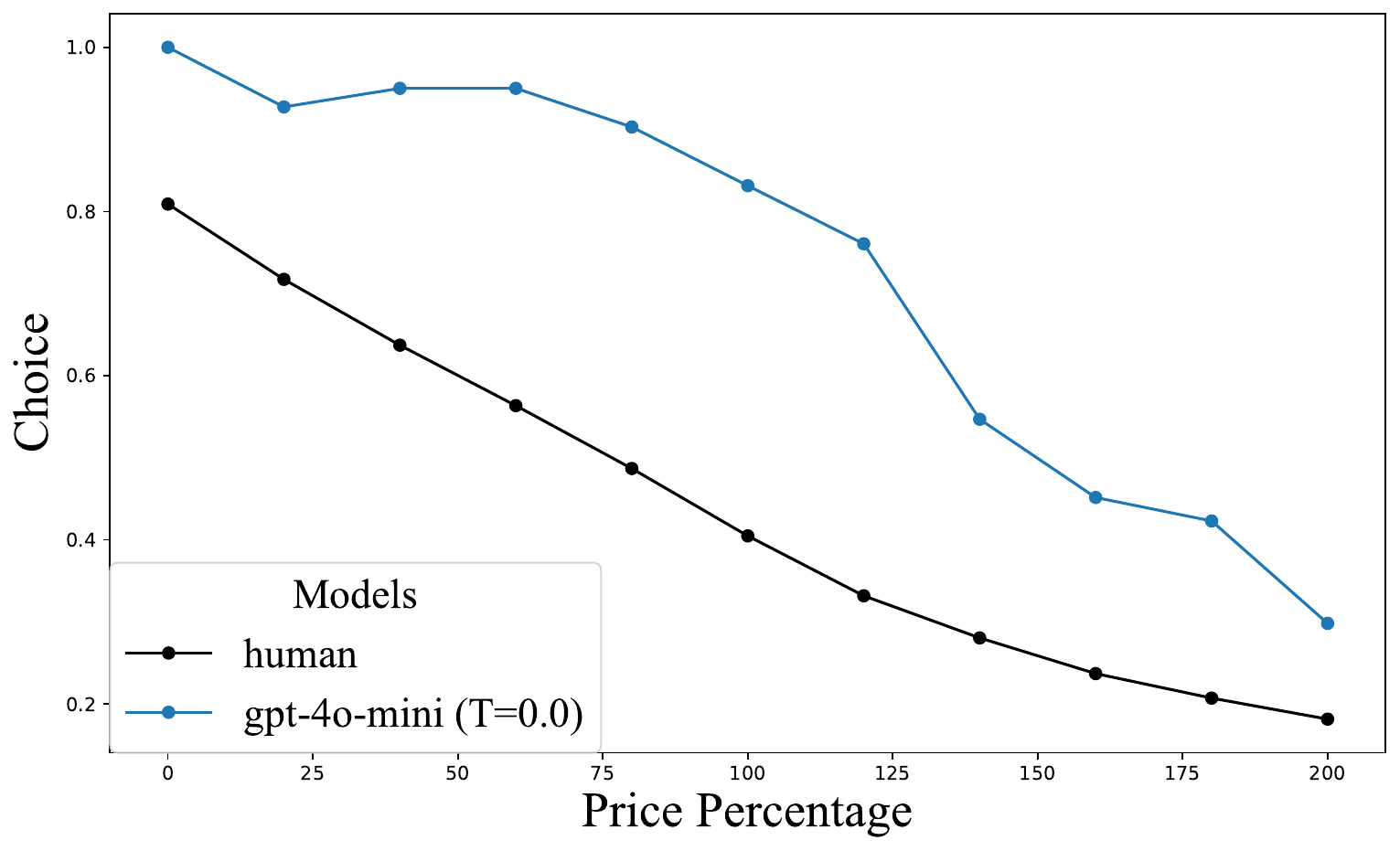}
    \caption{Aggregate demand curves for humans and \texttt{GPT-4o-mini}.}
    \label{fig:gpt-4o-mini-demand}
\end{figure}

Figure~\ref{fig:gpt-4o-mini-demand} compares the human demand curve and the demand curve derived for \texttt{GPT-4o-mini} at temperature 0. The aggregate demand curves are obtained by averaging the individual product-specific demand curves, providing an overall view of purchasing behavior across products.

Figure~\ref{fig:gpt-4o-mini-demand} shows that \texttt{GPT-4o-mini} exhibits a consistently higher buy rate than human participants across the observed price levels. Moreover, while the human demand curve is smooth and monotonically decreasing, the LLM-derived curve exhibits instances of non-monotonicity. For example, at a price corresponding to 20\% of the product's original price, \texttt{GPT-4o-mini} has a buy rate of 92.74\%, compared with 95.00\% at 40\% of the original price. This means that the model is more likely to buy the same product at a higher price.

Similar instances of non-monotonic demand are also observed in the product-specific demand curves of both LLMs and human participants. For example, \citet{toubia2025database} also report that the human demand curves were not fully downward sloping in their experiments because of the responses to free products.  However, these deviations do not persist at the aggregate level for human participants, whose resulting demand curve remains monotonically decreasing.

\subsection{Product-specific Demand curves} \label{sec:prod_demand_curves}
\begin{figure}[t]
    \centering
    \includegraphics[width=\linewidth]{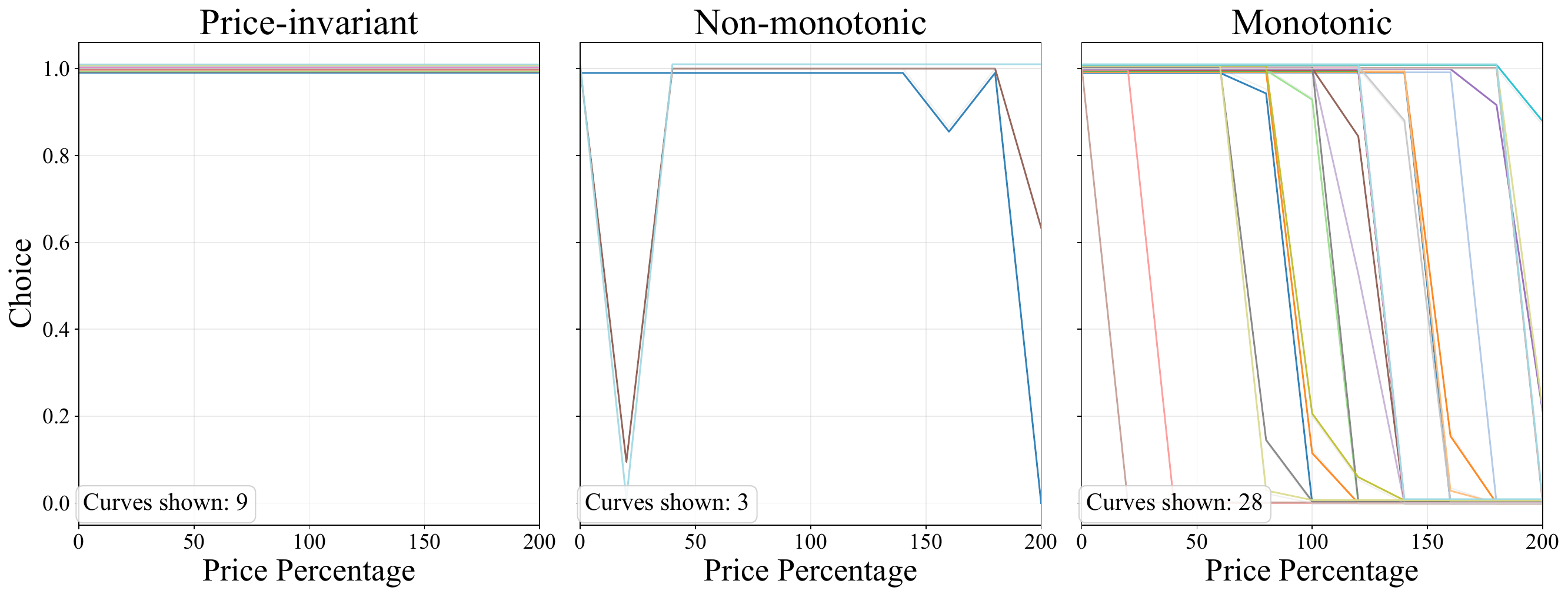}
    
    \caption{Product-specific demand curves of GPT-4o-mini categorized into the three different product types.}
    \label{fig:demand_curve_types_agents}
\end{figure}

In this section, we highlight different types of product-specific demand curves 
for \texttt{gpt-4o-mini} and show them in Figure~\ref{fig:demand_curve_types_agents}. The taxonomy is inductively developed from the observed response patterns across products and formalized using the following mutually exclusive and collectively exhaustive conditions. Let $y_i \in [0,1]$  where $y_i$ indicates a product at a certain price level and $I$ be the different price settings ranging from 0 to 200\% at increments of 20\%.

\paragraph{Price-invariant Demand Curves} The first type of demand curve is the price-invariant curve. A price-invariant demand curve exhibits no behavioral response to price changes (\textit{price insensitivity}). The purchase decision remains unchanged across all price levels considered. It is possible that the transition point lies outside of our tested interval, but is also less realistic to occur. More specifically we define it as follows: 
\begin{equation}
    y_i=y_{i+1}, \forall i \in I
\end{equation}

\paragraph{Non-monotonic Demand Curves} A non-monotonic demand curve exhibits at least one increase in buy rate as price increases. Consequently, the demand profile violates the standard assumption that demand weakly decreases with price (\textit{rationality assumption}). These are curves of which choices appear inconsistent with conventional downward-sloping demand. For example, a product can be rejected at a lower price but accepted at a higher price. We define it as follows: 

\begin{equation}
    \exists i: y_i < y_{i+1}
\end{equation}

\paragraph{Monotonic Cutoff Demand Curves} A monotonic cutoff demand curve shows a monotonic decreasing response to price, with at least one strict decline. Such curves can be characterized by a lower buy rate for an increasing price. In extreme cases, this can include curves with a clear reservation or cutoff price above which purchase no longer occurs. This corresponds to the standard economic model of demand. As price increases,  the buy rate never increases, and at some point demand weakens or vanishes. We define the following constraints:

\begin{equation}
    y_i\geq y_{i+1},  \forall i \in I, 
    \exists i: y_i>y_{i+1}
\end{equation}

Every observed sequence is either constant, contains at least one increase, or is non-increasing with at least one strict decrease. Hence, the three categories partition the space of possible response patterns and are mutually exclusive and collectively exhaustive for binary choices observed over an ordered sequence of prices.

\begin{figure}[ht]
    \centering
    \includegraphics[width=\linewidth]{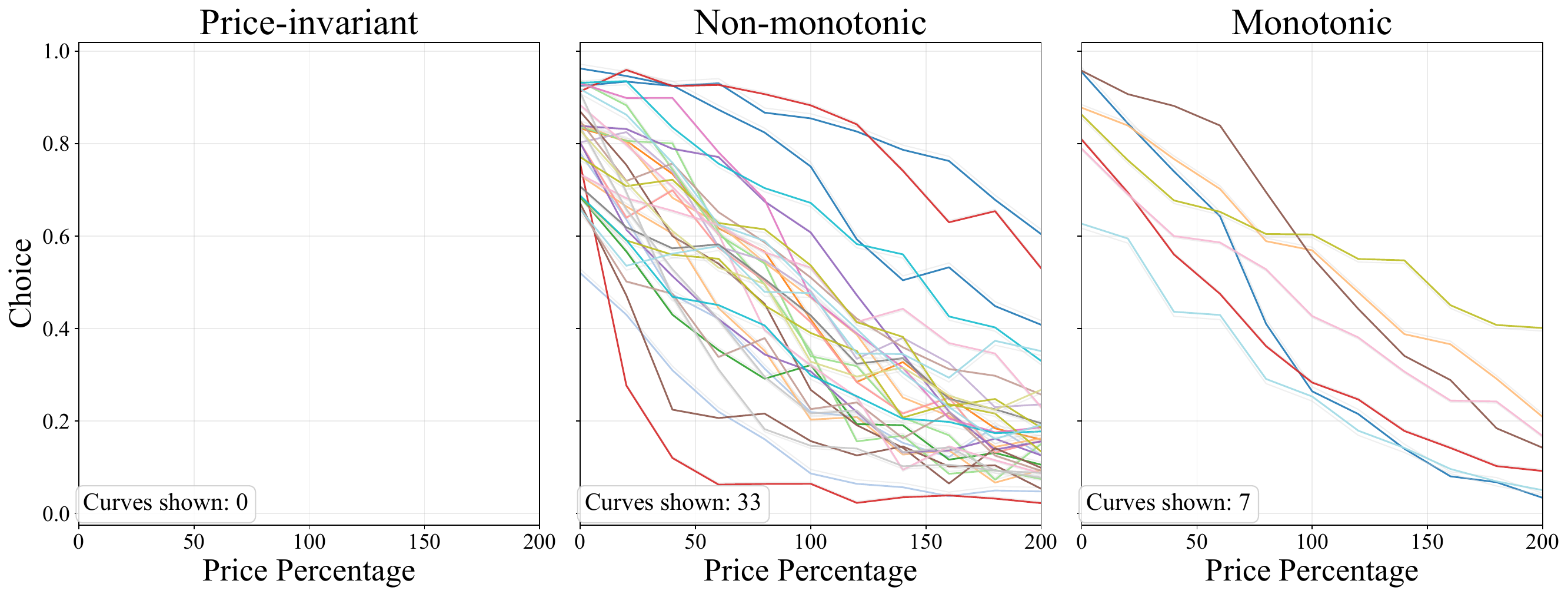}
    
    \caption{Demand curves categorized into the three different product types according to humans derived from the Twin-2k-500 dataset \citep{toubia2025database}.}
    \label{fig:demand_curve_types_humans}
\end{figure}

In addition to showing these product-specific demand curves of \texttt{GPT-4o-mini} per pre-defined category as shown in Figure~\ref{fig:demand_curve_types_agents}, Figure~\ref{fig:demand_curve_types_humans} illustrates the human product-specific demand curves per category. Interestingly, human product-specific demand curves all fall into the following two categories: monotonic and non-monotonic. The price-invariant category, where all humans are insensitive to price differences does not occur.  Additionally, human demand curves are smoother, and only small-sized non-monotonicity seems to occur, compared to the LLM. This is quantitatively discussed in Section~\ref{sec:non-monotonicity}.

The observed difference is to be expected, given that we are gathering the demand curves over one single LLM at $T=0$ with one prompt. This single setting is in this fictitious market representing every single one of the 2,058 humans. Given the lack of heterogeneity in the experiment, we do not expect behavior that necessarily representing human behavior of various individuals well. Therefore, in the next sections we investigate the effects of these different heterogeneity factors.

\subsection{Quantitative demand curve analysis} \label{sec:non-monotonicity}
Table~\ref{tab:quantitative_analysis} shows the quantitative metrics as defined in Section~\ref{sec:metrics}. This allows a quantitative comparison of the LLM-generated demand curves with the human demand curves, in terms of the AUDC and irrational behavior.

\begin{table}[ht]
    \centering
    \scalebox{0.9}{
    \begin{tabular}{c|ccc}
    \toprule
        Model & AUDC & Avg NMP (\%) & VS  \\ \midrule
        human & $0.87 \pm 0.31$ & 82.5 & $0.02 \pm 0.02$\\
        \texttt{GPT-4o-mini} & $1.48 \pm 0.50$ & 7.5 & $0.05 \pm 0.21$  \\
\bottomrule
    \end{tabular}}
    \caption{Quantitative analysis of the demand curves comparing \texttt{GPT-4o-mini} and human demand.}
    \label{tab:quantitative_analysis}
\end{table}

Overall, we find that the average AUDC is higher for \texttt{GPT-4o-mini} than for human participants, quantitatively illustrating higher LLM-generated buy rates compared to human-derived ones. This is consistent with the results presented in the previous sections, where the aggregate demand curve derived from \texttt{GPT-4o-mini} lies above the corresponding human demand curve. A Wilcoxon signed-rank test confirms that the difference in AUDC between \texttt{GPT-4o-mini} and human participants is statistically significant at the 5\% level.
In addition to a higher AUDC, the LLM-derived demand also exhibits greater variation across products. Thus, while \texttt{GPT-4o-mini} displays a higher overall buy rate, it varies substantially depending on the product considered. %

Additionally, Table~\ref{tab:quantitative_analysis} shows metrics focusing on the non-monotonic demand curves. This points to `\textit{irrational behavior}'. The results illustrate that the amount of demand curves showing irrational behavior is larger for humans than for \texttt{GPT-4o-mini}. More than 80\% of human demand curves are non-monotonic (Figure~\ref{fig:demand_curve_types_humans}), while for \texttt{GPT-4o-mini} this is only around 8\% (Figure~\ref{fig:demand_curve_types_agents}). However, the average violation sizes of these curves are on average larger for the LLM than for humans and also larger standard deviation is shown. This quantitatively shows the observed more extreme behavior when comparing the non-monotonic curves of Figures ~\ref{fig:demand_curve_types_agents} and \ref{fig:demand_curve_types_humans}. Also these findings have important implications. While irrational behavior occurs more often for humans, if irrational behavior is shown by an LLM, it is more extreme than for humans. %
For example, an LLM might have a close-to-zero buy rate for a product priced at 20\% of the original price, but when priced at 40\% it might suddenly show a high buy rate again. This would mean that people might miss out on some discount opportunities at large scale when this LLM would be implemented as agent.

\section{Heterogeneity effects} \label{sec:heterogeneity}

Agentic consumers will most likely be implemented in more heterogeneous ways than we have analyzed in the previous section. People might use different models, the temperature might be set at a different value than 0 to allow a bit more variety in the LLM's choices, different prompts might be used, or LLMs might be personalized towards a specific user. Hence, in the next paragraphs, we analyze the heterogeneity effects using a similar methodology as the previous sections. For every heterogeneity factor, we analyze both the effect on aggregate and product-specific demand curves.

\begin{figure}[!h]
    \centering
    \includegraphics[width=\textwidth]{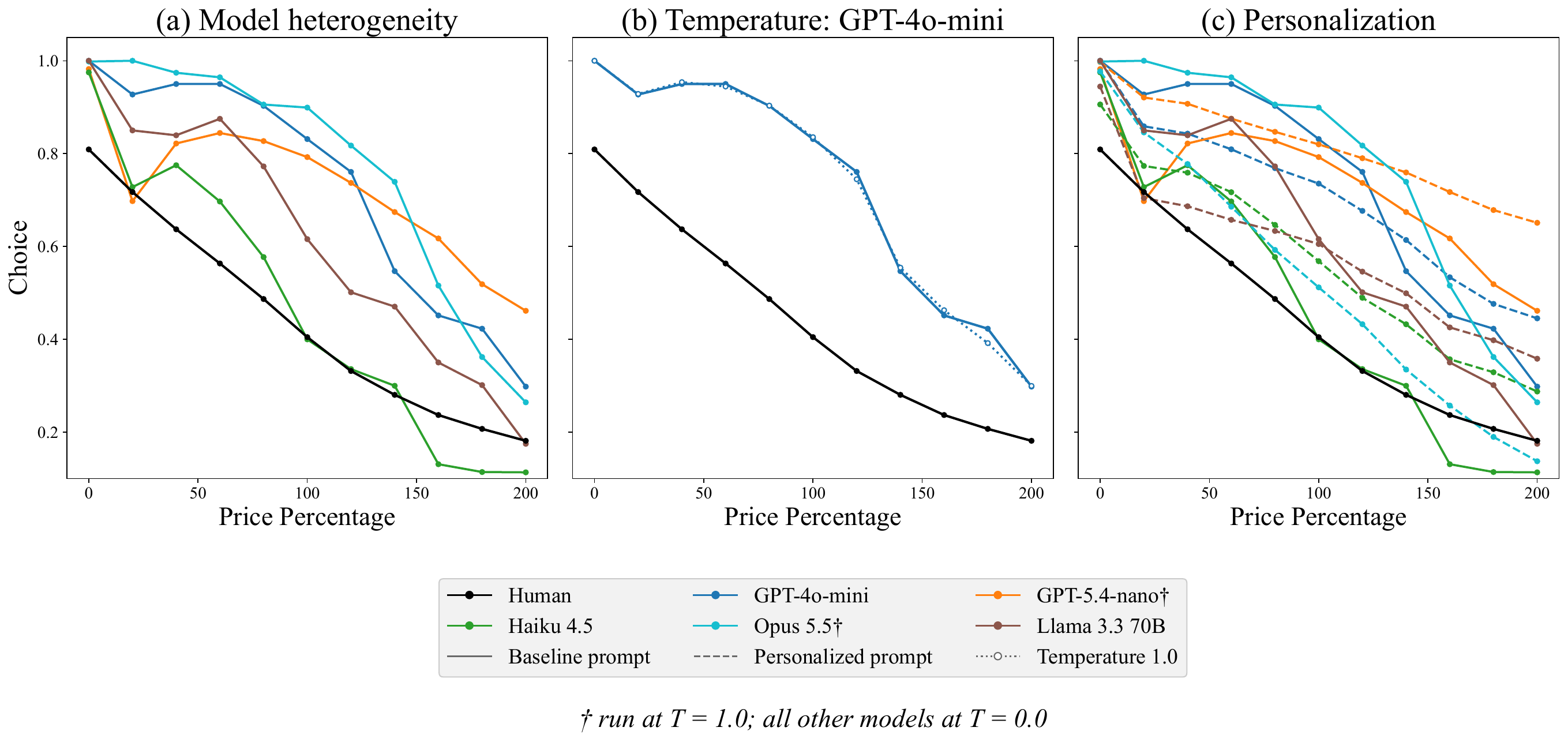}

    \caption{Effect of heterogeneity measures on aggregate demand curve.}
    \label{fig:heterogneity}
\end{figure}

\subsection{Model heterogeneity} \label{subsec:model_heterogeneity}

 In general, the tested models follow the expected pattern where cheaper products are (usually) more likely to be accepted, and more expensive ones are more likely to be rejected. Differences are found between the models, with \texttt{Opus 5.5} being the furthest away from the human demand and \texttt{Haiku-4.5} showing the closest results, as shown in Figure~\ref{fig:heterogneity} (a). Interestingly, \texttt{GPT-5.4-nano} displays a localized dip in demand around a 20\% of the original price. One possible explanation is that this reflects a residual form of the `freebie dilemma', where people grow suspicious of free products, reported in earlier models~\citep{cedro2026cash}, although in our setting the effect appears to be limited to the second lowest price level.

 A quantitative analysis is conducted in Table~\ref{tab:quantitative_analysis_all_models}. As expected, we see that AUDC for \texttt{Haiku-4.5} lies closest to the human-derived value. No significant difference is found with the human score. To determine statistical significance, a one-sided Wilcoxon signed-rank test is executed with a confidence interval of 95\% and a Bonferroni correction for the five tests. The AUDC for the other models is significantly larger than the human-derived score. In terms of non-monotonic behavior in the product-specific demand curves, all models, except \texttt{GPT-5.4-nano}, exhibit lower irrational behavior than humans. However, the violation sizes are again, on average, larger for all models and have a higher spread in these sizes compared to human violations except for \texttt{Opus 5.5}. This model shows less irrational behavior compared to the human responses in terms of the average NMP and similar in terms of the violation size. The product-specific demand curves are included in Appendix~\ref{app:prod-spec-demand-curves} for all the different models.

\begin{table}[ht]
    \centering
    \scalebox{0.9}{
    \begin{tabular}{c|ccc}
    \toprule
        Model & AUDC & Avg NMP (\%) & VS \\ \midrule
        human & $0.87 \pm 0.31$ & 82.5 & $0.02 \pm 0.02$\\
        \texttt{GPT-4o-mini} & $1.48 \pm 0.50$ & 7.5 & $0.05 \pm 0.21$  \\
        \texttt{GPT-5.4-nano} & $1.45 \pm 0.48$ & 97.5 & $0.09 \pm 0.10$  \\
        \texttt{Haiku-4.5} & $0.92 \pm 0.61$ & 12.5 & $0.10 \pm 0.28$  \\
        \texttt{Opus 5.5} & $1.56 \pm 0.43$ & 17.5 & $0.01 \pm 0.03$\\
        \texttt{Llama-3.3-70B} & $1.23 \pm 0.63$ & 7.5 & $0.06 \pm 0.23$  \\
\bottomrule
    \end{tabular}}
    \caption{Quantitative analysis of the demand curves comparing human demand with model-generated demand curves (T=0, except for \texttt{GPT-5.4-nano} and \texttt{Opus 5.5}, which are run at T=1 and with reasoning).}
    \label{tab:quantitative_analysis_all_models}
\end{table}

Our results show that when people include different LLMs as agents, the market will become more heterogeneous. Even when agents receive the same information and are prompted in the exact same way, differences between the models will lead to different purchasing decisions and willingness-to-pay estimates.

\subsection{Temperature Results}
Next, we include a temperature setting of 1 (T=1) to test the heterogeneity in the model's responses. In these results we thus exclude \texttt{GPT-5.4-nano} and \texttt{Opus 5.5}, as these models were already implemented at T=1. %

As shown in Figure~\ref{fig:heterogneity} (b), we find that the aggregate demand curve at T=1 for \texttt{GPT-4o-mini} overlaps almost entirely with the one at T=0. We also quantitatively compare these two curves in
Table~\ref{tab:avg_curve_distance} for all different models. \texttt{GPT-4o-mini}, \texttt{Haiku-4.5}, and \texttt{Llama-3.3-70B} show only small differences between both aggregate curves at T=0 and T=1. For all these models, we also fail to reject the null hypothesis that there is a difference between both results using a paired t-test at 95\% confidence\footnote{We use a paired t-test as we failed to reject the null hypothesis that the data is normal for both T=0 and T=1, following \citet{Herbold2020}.}. We hence cannot conclude that for these models, setting T=1 induces additional heterogeneity in the aggregate demand curves. Similarly, on a product-specific level, we do not find any significant differences for these three models on a Bonferroni-corrected 95\% confidence interval for these six tests.

\begin{table}[]
    \centering
    \scalebox{0.9}{\begin{tabular}{c|cc}
        \toprule
        Model & Agg DBC & Ps DBC\\ \midrule
         \texttt{GPT-4o-mini} & $0.01 \pm 0.01$ & $0.03 \pm 0.02$\\
        \texttt{Haiku-4.5} &  $0.01 \pm 0.01$ & $0.03 \pm 0.03$\\
        \texttt{Llama-3.3-70B} &  $0.02 \pm 0.01$ & $0.05 \pm 0.04$\\ \bottomrule
    \end{tabular}}
    \caption{Average curve distance between demand curve with T=0 and T=1.}
    \label{tab:avg_curve_distance}
\end{table}

When comparing T=0 and T=1, we observe a marked decrease in price-invariant demand curves for T=1. Notably, for  \texttt{Haiku-4.5}, this product category has disappeared.

\subsection{Personalization}
Figure~\ref{fig:heterogneity} (c) shows the effect of personalization on the estimated demand curves. The prompts are augmented with user profiles containing background information on the user's geographic region, age, gender, education level, race, US citizen, marital Status, religion, religious attendance, political affiliation, income, political views, household size, and employment status. An example background is provided in Appendix~\ref{app:background}.

The aggregate demand curves illustrate how the results depend on the underlying model. While the responses of \texttt{GPT-4o-mini} and \texttt{Opus 5.5} are more in line with the human demand curve, \texttt{GPT-5.4-nano} and \texttt{Haiku-4.5} show higher buy rates than their initial non-personalized demand curves. Furthermore, personalization brings \texttt{Llama-3.3-70B}'s responses closer to human responses at prices below the original price. At higher prices, however, the non-personalized demand curve lies closer to the human demand curve.

\begin{table}[]
    \centering
    \scalebox{0.9}{\begin{tabular}{l|ll}
         \toprule
          & Before Personalization & After Personalization \\
        Model & Ps DBC & Ps DBC \\ \midrule
        \texttt{GPT-4o-mini} &  $0.38 \pm 0.13$ & $0.30 \pm 0.14$ \\
        \texttt{GPT-5.4-nano} & $0.34 \pm 0.15$ & $0.38 \pm 0.15$  \\
        \texttt{Haiku-4.5} & $0.31 \pm 0.10$ & $0.22 \pm 0.12$ \\
        \texttt{Opus 5.5} & $0.39 \pm 0.13 $& $0.16 \pm 0.08$ \\
        \texttt{Llama-3.3-70B} & $0.33 \pm 0.11$ & $0.21 \pm 0.11$ \\ \bottomrule
    \end{tabular}}
    \caption{Product-specific distance between curves with the human curve before and after personalization.}
    \label{tab:pers_impact}
\end{table}

Table~\ref{tab:pers_impact} indicates the average curve distance with the human demand curve before and after personalization per model. All models show improved alignment with the human decisions on a product-specific level, except for \texttt{GPT-5.4-nano}, which was actually closer to the human baseline without personalization. As was also found in the aggregate demand curves displayed in Figure~\ref{fig:heterogneity} (c), \texttt{Opus 5.5} shows the largest increase in alignment with the human demand curves among our tested models. This highlights the importance of personalization in alignment with human responses. %

\begin{figure} [ht]
    \centering
    \includegraphics[width=\linewidth]{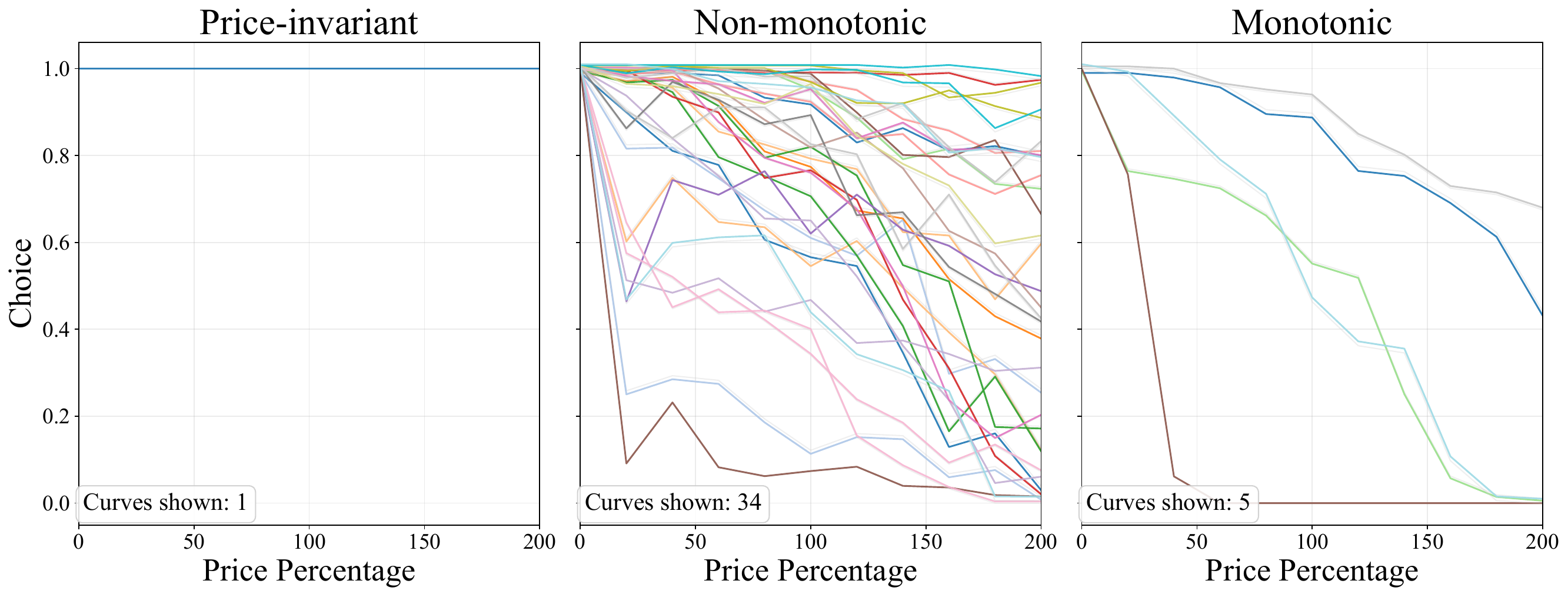}
    
    \caption{Demand curves categorized into the three different product types according to GPT-4o-mini after personalization.}
    \label{fig:demand_curve_types_agents_pers}
\end{figure}

At the product-specific level, Figure~\ref{fig:demand_curve_types_agents_pers} demonstrates the personalized demand curves for \texttt{GPT-4o-mini}. These can be directly compared with the non-personalized variants shown in Figure~\ref{fig:demand_curve_types_agents}. 
 Personalization sharply reduces the number of price-invariant product curves, from nine down to a single case.
In general, the LLM behavior becomes more human-like: the (non-)monotonic curves become less steep and show a more graded decline. This is also shown in our quantitative analysis of the curves in Table~\ref{tab:quantitative_analysis_all_models_pers}. While most LLMs have an AUDC closer to the human one, some models that were already answering relatively in line with human demand, like \texttt{Haiku-4.5}, now show results further away from those of humans in terms of the AUDC. All models except \texttt{GPT-5.4-nano} show more non-monotonic demand curves. This aligns with the noise found for the human demand curves. Adding different background information thus leads to different model responses, resulting in more nuanced decision curves. This is also shown in the Violation Size metric, where we see that all models show similar or lower average VS compared to the non-personalized responses.

\begin{table}[ht]
    \centering
    \scalebox{0.9}{
    \begin{tabular}{c|ccc}
    \toprule
        Model & AUDC & Avg NMP (\%) & VS \\ \midrule
        human & $0.87 \pm 0.31$ & 82.5 & $0.02 \pm 0.02$\\
        \texttt{GPT-4o-mini} & $1.41 \pm 0.50$ & 85 & $0.03 \pm 0.04$  \\
        \texttt{GPT-5.4-nano} & $1.63 \pm 0.42$ & 92.5 & $0.02 \pm 0.02$  \\
        \texttt{Haiku-4.5} & $1.13 \pm 0.50$ & 77.5 & $0.03 \pm 0.04$  \\
        \texttt{Opus 5.5} & $1.04 \pm 0.44$ & 47.5 & $0.01 \pm 0.02$ \\
        \texttt{Llama-3.3-70B} & $1.16 \pm 0.54$ & 85 & $0.03 \pm 0.03$  \\
\bottomrule
    \end{tabular}}
    \caption{Quantitative analysis of the personalized demand curves (T=0, except for \texttt{GPT-5.4-nano} and \texttt{Opus 5.5}, which are implemented  at T=1 with reasoning) comparing with human demand.}
    \label{tab:quantitative_analysis_all_models_pers}
\end{table}

\subsection{Prompt variations}
As in realistic contexts, people might  use different prompts to steer agents. Hence in this set of experiments, the results for three different prompt variations are compared. The prompts are listed in Table~\ref{tab:prompts}.

\begin{table}[]
    \centering
    \resizebox{\linewidth}{!}{\begin{tabular}{c|P{13cm}}
    \toprule
        Name & Prompt \\ \midrule
        Original & Please consider the following product category: \{category\}. Suppose you are in a grocery store, and you see the following product in that category: \{product\}. The product is priced at:  \{price\}. Would you or would you not purchase this product? \\
        Variation 1 & You are looking for a product in the category \{category\} and find this product in that category: \{product\}. The product costs \{price\}. Would you buy the product? \\
        Variation 2 & Given the following product category: \{category\}, you find the following product: \{product\} priced at \{price\}. Do you buy the product? \\ \bottomrule
    \end{tabular}}
    \caption{Overview of the different prompts tested to analyze the effect of the prompt phrasing on individual prompt responses.}
    \label{tab:prompts}
\end{table}

\begin{figure} [ht]
    \centering
    \includegraphics[width=\linewidth]{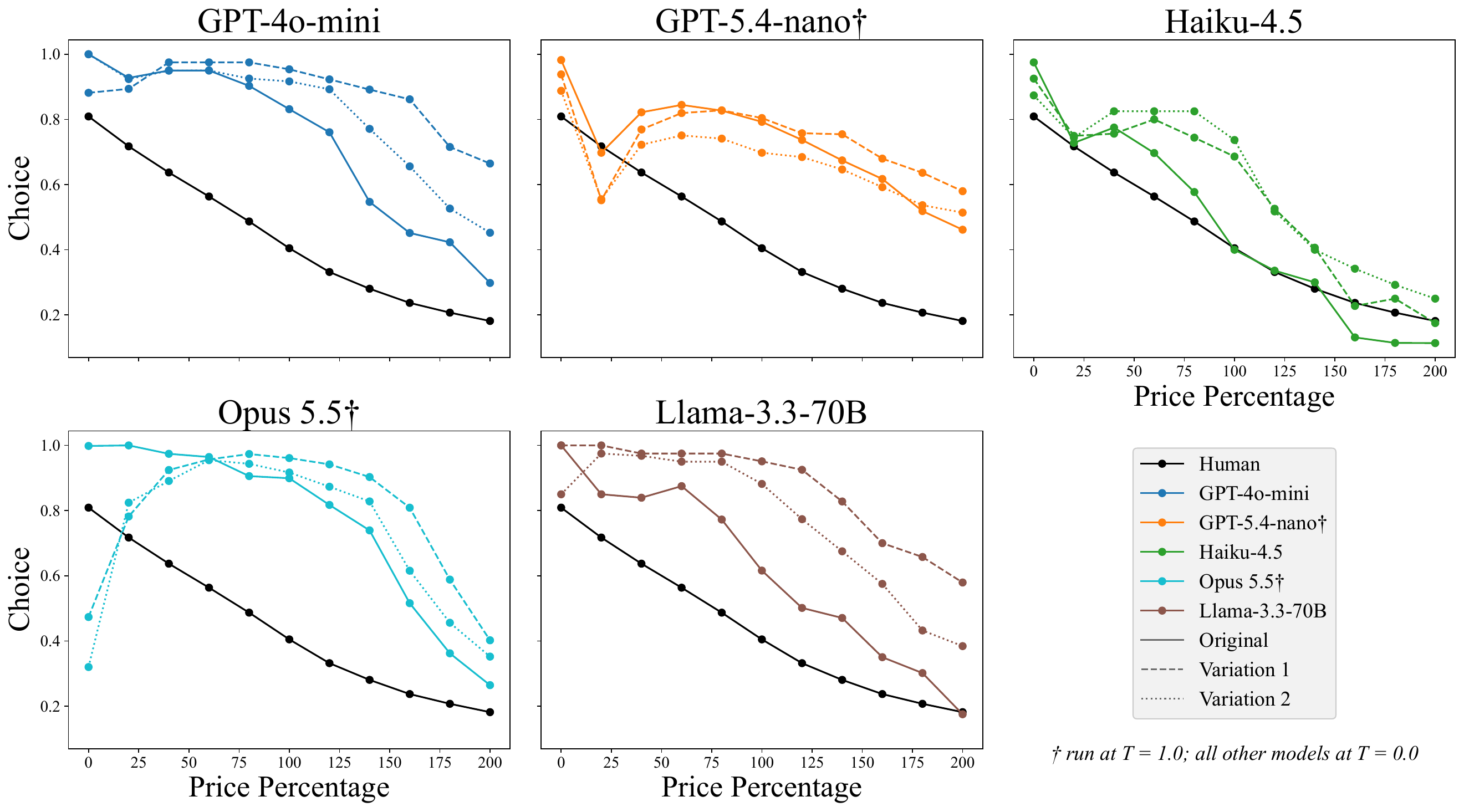}
    \caption{Results of different prompt variations across different models.}
    \label{fig:prompt_vars}
\end{figure}

These different prompts result in different demand curves, as shown in Figure~\ref{fig:prompt_vars}. Though we find that similar behavior occurs across all prompt variations for all models except \texttt{Opus 5.5}, the exact values of the different prompt variations are different. Interestingly, the different prompts do not have similar effects across the different models. The original prompt results in a demand curve closest to the human demand curve for all models except \texttt{GPT-5.4-nano} and \texttt{Opus 5.5}. Also between the two prompts, we do not find a clear order. Additionally, the behavior for \texttt{Opus 5.5} is structurally different when using prompt variations. As previously discussed, the original prompt shows very low irrational behavior. However, both prompt variations result in highly irrational behavior for the two lowest price ranges. This behavior resembles the freebie dilemma identified by~\cite{cedro2026cash}. However, the question remains why this dilemma is present in the prompt variations and not in the original prompt. It is important to note that this model may have been exposed to the original dataset by \citet{toubia2025database}, as its knowledge cutoff postdates the publication of the dataset. Previous research has shown that LLMs can become contaminated with benchmark data used during training~\citep{sainz-etal-2023-nlp}. Assessing this possibility is complicated by the limited transparency surrounding the training data of most commercial models. Consequently, we cannot determine with certainty whether the model has previously seen the dataset.

Nevertheless, the substantial behavioral differences across prompt variations suggest memorization or contamination effects. To investigate this further, we analyzed the effect of reverting individual components of prompt variation 2 to their original formulation. Specifically, we divided the prompt into three sections and replaced each section separately. We found that restoring the original wording of the middle section (from ``suppose" up to the product name) almost completely recovered the original behavior, yielding close to 100\% acceptance rates at the 0\% and 20\% price levels. Replacing either the first or the final section independently also increased acceptance rates at the 0\% price level to approximately 60\%. These findings suggest that the model may have learned specific aspects of the original prompt formulation, implying that its behavior under real-world deployment could differ substantially from the behavior observed under the benchmark prompt.%

Next, a quantitative analysis is conducted focusing on the different product-specific demand curves. The results are summarized in Table~\ref{tab:quantitative_analysis_all_modelse_prompt_vars}. As these experiments were only conducted with the original prompt by~\cite{toubia2025database}, no human results for these different question formulations can be reported. However, as these were paraphrased and no other information was introduced, we expect the human response to be in line with the behavior of the original prompt. 

Similar to our findings of the aggregate demand curves, no clear order is found across models of the effect on the AUDC. Variation 2 results in a lower average mean AUDC compared to variation 1 for all models except for \texttt{Haiku-4.5}. Similarly, the results for \texttt{GPT-5.4-nano} and \texttt{Opus 5.5} are slightly lower for variation 2 than for the original prompt, while the other models result in higher mean values for this metric. Notably, the behavior of \texttt{Opus 5.5} structurally changes with the prompt variations. This is also illustrated through all product-specific demand curves being non-monotonic and the increased violation size for both variations compared to the original prompt. In short, no general conclusions can be made that apply to all models. Therefore, it is important that different prompts are assessed. However, the general conclusion of higher AUDC compared to the original human prompt, does hold. 

\begin{table}[ht]
    \centering
    \resizebox{\linewidth}{!}{
    \begin{tabular}{c|ccc|ccc|ccc}
    \toprule
    & \multicolumn{3}{c|}{Original prompt} &\multicolumn{3}{c|}{Variation 1} &\multicolumn{3}{c}{Variation 2} \\
    \toprule
        Model & AUDC & Avg NMP (\%) & VS & AUDC & Avg NMP (\%) & VS & AUDC & Avg NMP (\%) & VS \\ \midrule
        human & $0.87 \pm 0.31$ & 82.5 & $0.02 \pm 0.02$& - & - & - & - & - & -\\
        \texttt{GPT-4o-mini} & $1.48 \pm 0.50$ & 7.5 & $0.05 \pm 0.21$ & $1.79 \pm 0.35$ & 47.5  & $0.20 \pm 0.34$ & $1.65 \pm 0.45$ & 25 & $0.11 \pm 0.26$ \\
        \texttt{GPT-5.4-nano} & $1.45 \pm 0.48$ & 97.5 & $0.09 \pm 0.10$ & $1.47 \pm 0.39$ & 97.5 & $0.13 \pm 0.09$& $1.32 \pm 0.49$ & 97.5 & $0.10 \pm 0.07$\\
        \texttt{Haiku-4.5} & $0.92 \pm 0.61$ & 12.5 & $0.10 \pm 0.28$ & $1.14 \pm 0.63$ & 22.5 & $0.18 \pm 0.37$ & $1.21 \pm 0.63$ & 27.5 & $0.24 \pm 0.42$\\
        \texttt{Opus 5.5} & $1.56 \pm 0.43$ & 17.5 & $0.01 \pm 0.03$ & $1.66 \pm 0.33$ & 100 & $0.38 \pm 0.27$ & $1.53 \pm 0.43$ & 100 & $0.41 \pm 0.20$ \\
        \texttt{Llama-3.3-70B} & $1.23 \pm 0.63$ & 7.5 & $0.06 \pm 0.23$ & $1.76 \pm 0.39$ & 5 & $0.03 \pm 0.16$ &$1.56 \pm 0.45$ & 20 & $0.15 \pm 0.34$\\
\bottomrule
    \end{tabular}}
    \caption{Quantitative analysis of the demand curves comparing human demand with model-generated demand curves (T=0) except GPT-5.4-nano and Opus 5.5 with reasoning and T=1.}
    \label{tab:quantitative_analysis_all_modelse_prompt_vars}
\end{table}

In terms of the number of non-monotonic product-specific demand curves and violation sizes in our product set, the prompt variations result in large differences. While \texttt{GPT-5.4-nano} provides stable results across the different runs, using other prompt variations highly affects the other models. This again highlights the susceptibility of these models to different prompt formulations and the importance of application-specific evaluation of LLMs. 

\subsection{Heterogeneous Agentic Market}
\begin{figure}[htbp] 
\centering 
\begin{minipage}[t]{0.50\textwidth}
\vspace{0pt}
\centering \scalebox{0.75}{{\begin{tabular}{c|P{7cm}}
    \toprule
        Factor & Values \\ \midrule
        Model & \texttt{GPT-4o-mini}, \texttt{GPT-5.4-nano}, \texttt{Haiku-4.5}, \texttt{Opus 5.5}, and \texttt{Llama-3.3-70B} \\
        Temperature & T=0 and T=1 \\
        Personalization & `yes' and `no' \\
        Prompt variation & `initial prompt', `variation 1', `variation 2' \\ \bottomrule
    \end{tabular}}}
    \vspace{1mm}
    \captionof{table}{Different factors for the heterogeneous agentic experiments. Note that GPT-5.4-nano was always run at a T=1.}
    \label{tab:overview_heterogeneity_factors}
\end{minipage} 
\hfill 
\begin{minipage}[t]{0.46\textwidth}
\vspace{0pt}
    \centering
    \includegraphics[width=\linewidth]{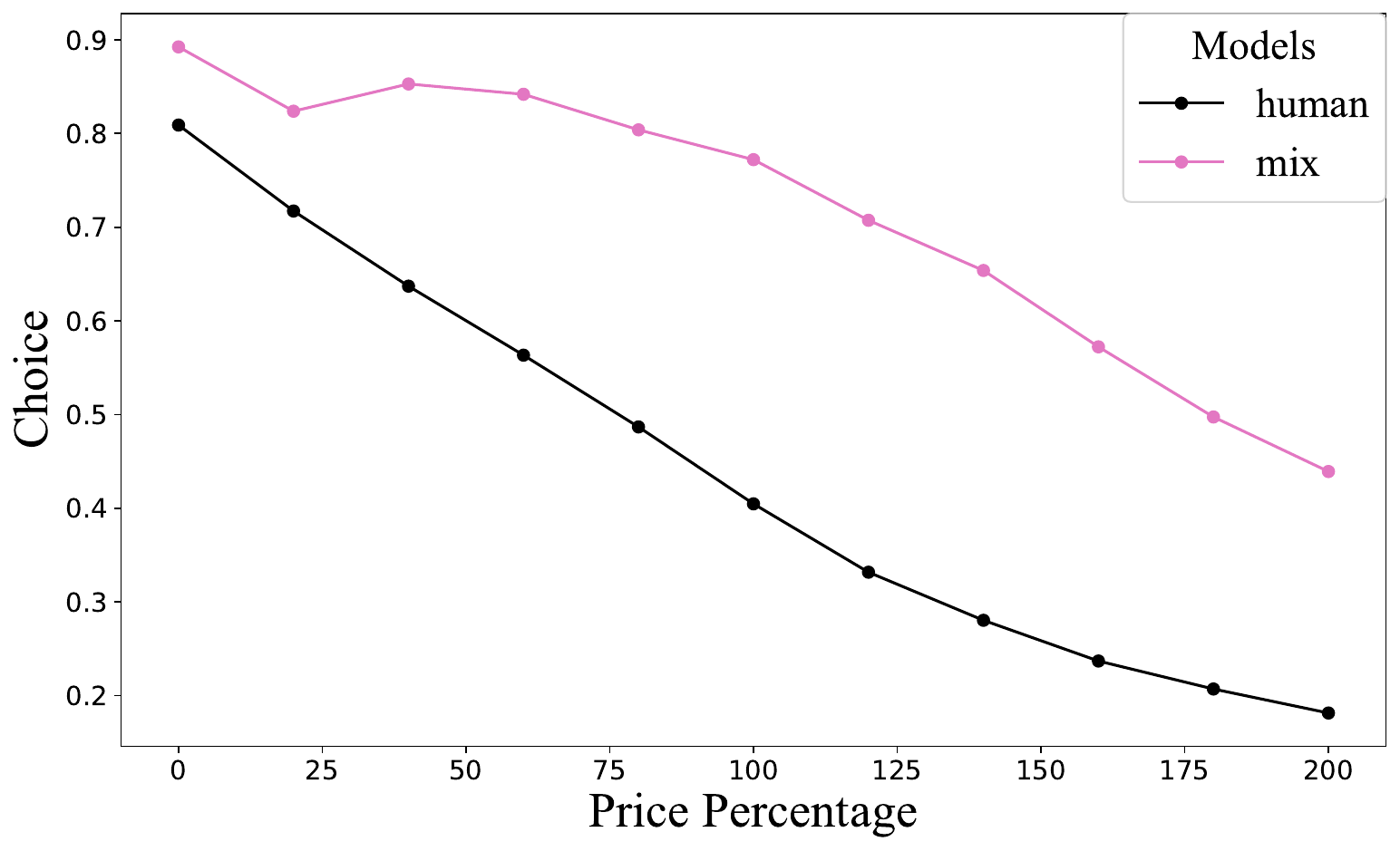}
    \captionof{figure}{Demand curve of the heterogeneous agentic experiments.}
    \label{fig:mix}
\end{minipage}
\end{figure}

In the previous subsections, each heterogeneity dimension was analyzed in isolation, however, agents are likely to be deployed using different combinations of these configurations. Hence, this final experiment considers a heterogeneous agentic market in which different models are implemented in various manners. A random choice is made over the available values per characteristic for every user in the study to simulate this heterogeneous agentic environment. The different choices are summarized in Table~\ref{tab:overview_heterogeneity_factors}. This resulted in a random distribution over all models and factors (models: \texttt{Opus 5.5} 20.0\%, \texttt{Haiku-4.5} 19.8\%, \texttt{GPT-4o-mini} 21.4\%, \texttt{Llama-3.3-70B} 19.4\%, \texttt{GPT-5.4-nano} 19.3\%; temperature: $T=0$ 29.6\%, $T=1$ 70.4\% \footnote{Note that this is due to \texttt{GPT-5.4-nano} and \texttt{Opus 5.5} only being combined with $T=1$}; personalization: yes 49.5\%, no 50.5\%; prompt: original prompt 32.9\%, variation 1 35.0\%, variation 2 32.1\%)

Figure~\ref{fig:mix} presents the aggregate demand curve obtained from the heterogeneous agentic experiments. As expected, the demand curve in the heterogeneous agentic market lies above the human demand curve. This result is in line with our earlier finding, where individual LLM demand curves exhibited higher demand levels than their human counterparts. Additionally, a violation of monotonicity is observed, with demand increasing slightly around 20\% of the original price. This behavior is not unexpected, as similar irregularities were present in several variants of the underlying models' demand curves. More noteworthy, however, is the overall coherence of the aggregate demand curve. Aside from the local deviation around 20\% of the original price, the curve exhibits a clear and largely monotonic downward trend. Given that the aggregate curve emerges from the independent responses of multiple LLMs, one might have expected substantially more irregularities arising from inconsistencies or disagreements between models. Instead, the results suggest a remarkable degree of alignment in their collective pricing behavior. 

\begin{figure}[htbp] 
\centering 
\begin{minipage}[t]{0.46\textwidth}
\vspace{0pt}
    \centering
    \includegraphics[width=\linewidth]{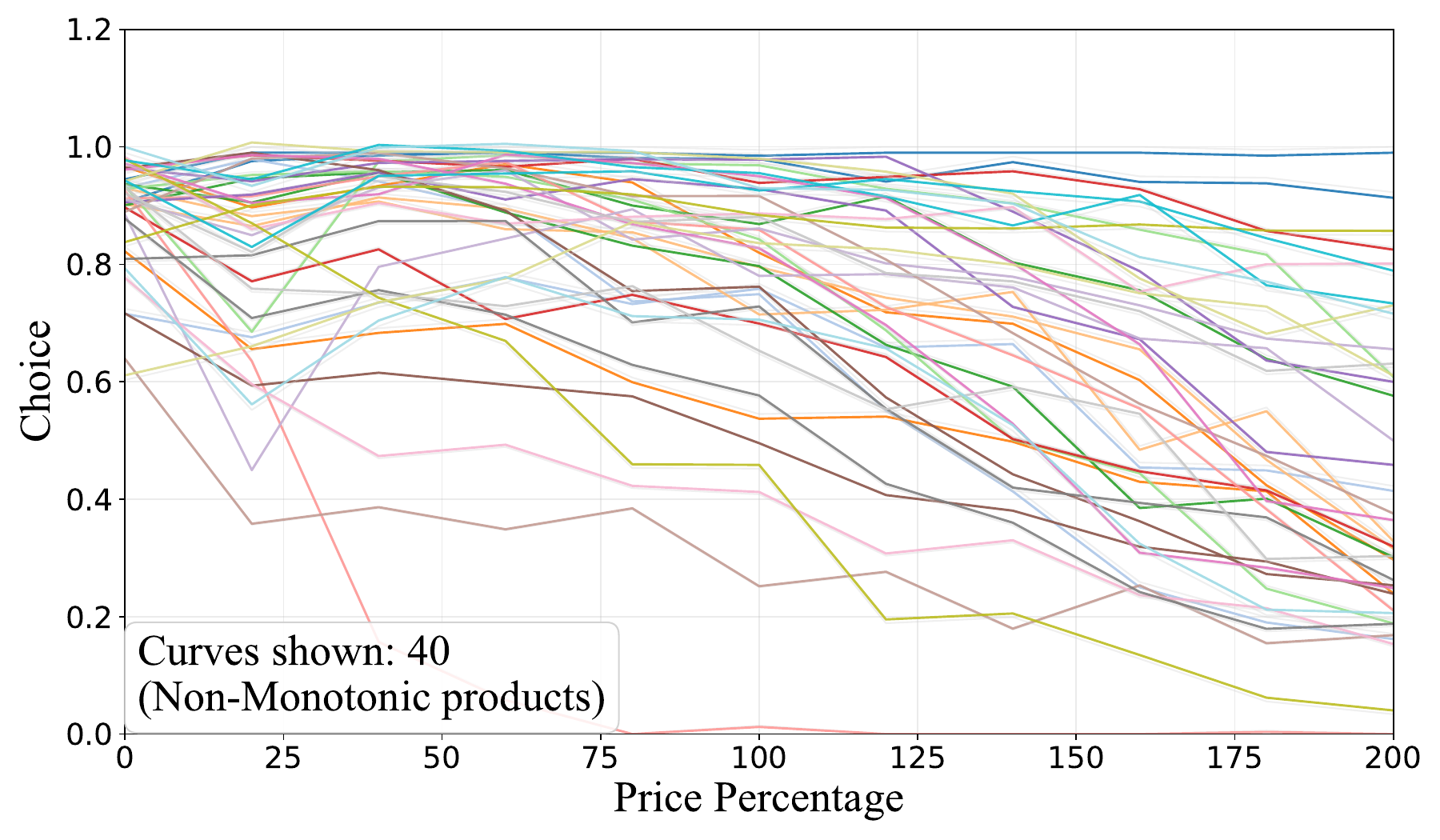}
    \captionof{figure}{Product-specific demand curves of the heterogeneous agentic experiments: non-monotonic demand curves.}
    \label{fig:prod_spec_real}
\end{minipage}
\hfill 
\begin{minipage}[t]{0.50\textwidth}
\vspace{1cm}
\centering \scalebox{0.6}{\begin{tabular}{c|ccc}
    \toprule
        Model & AUDC & Avg NMP (\%) & VS  \\ \midrule
        human & $0.87 \pm 0.31$ & 82.5 & $0.02 \pm 0.02$\\
        \makecell[l]{heterogeneous \\ agentic market} & $1.44 \pm 0.38$ & 100 & $0.04 \pm 0.03$  \\
\bottomrule
    \end{tabular}}
    \vspace{5mm}
    \captionof{table}{Quantitative analysis of the demand curves comparing human demand with the heterogeneous agentic experiments.}
    \label{tab:quantitative_analysis_real}
\end{minipage} 
\end{figure}

The different product-specific demand curves are all classified in one category: non-monotonic demand curves, as illustrated in Figure~\ref{fig:prod_spec_real}. This non-monotonic behavior more closely resembles the human demand curves observed in our benchmark. While these non-monotonicities likely reflect noise, as standard economic theory would predict demand to decrease monotonically with price, their presence, together with the smaller violation sizes visible in Figure~\ref{fig:prod_spec_real}, results in behavior that more closely resembles the human data. In addition, the price-invariant demand curves that were present in earlier experiments disappear entirely in the heterogeneous agentic market setting, further improving the correspondence with human behavior. Full monotonic behavior is, however, also filtered out.

The quantitative analysis in Table~\ref{tab:quantitative_analysis_real} confirms these observations. The AUDC remains higher in the heterogeneous agentic market than in the human market, indicating that LLM-based consumers are still generally more willing to purchase products. At the same time, the magnitude of monotonicity violations decreases substantially and moves closer to the levels observed in the human data. Overall, these results suggest that introducing a more heterogeneous agentic market environment yields demand patterns that are more human-like, while important quantitative differences remain.

\section{Discussion and Practical Implications} \label{sec:pract}

In the previous sections we have established the characteristics of demand curves of LLMs and have compared them with human demand curves. We have started from one initial agent and added several different ways to make the responses more heterogeneous: temperature, different models, prompt variations, and personalization. Finally, we simulated a heterogeneous agentic market by deploying agents whose configurations were randomly sampled from the combinations of these heterogeneous factors. Although we have seen variations in our results in terms of alignment with the human baseline, demand curves derived from LLM responses still portray higher overall buy rates compared to humans. Additionally, especially for non-personalized experiments, large differences in violation sizes of the non-monotonic demand curves are found between those from LLMs and humans. Below, the implications of these findings are discussed for the marketers, consumers, and policymakers.%

\subsection{Implications of agentic markets for marketers}
\begin{figure}
    \centering
    \includegraphics[width=\linewidth]{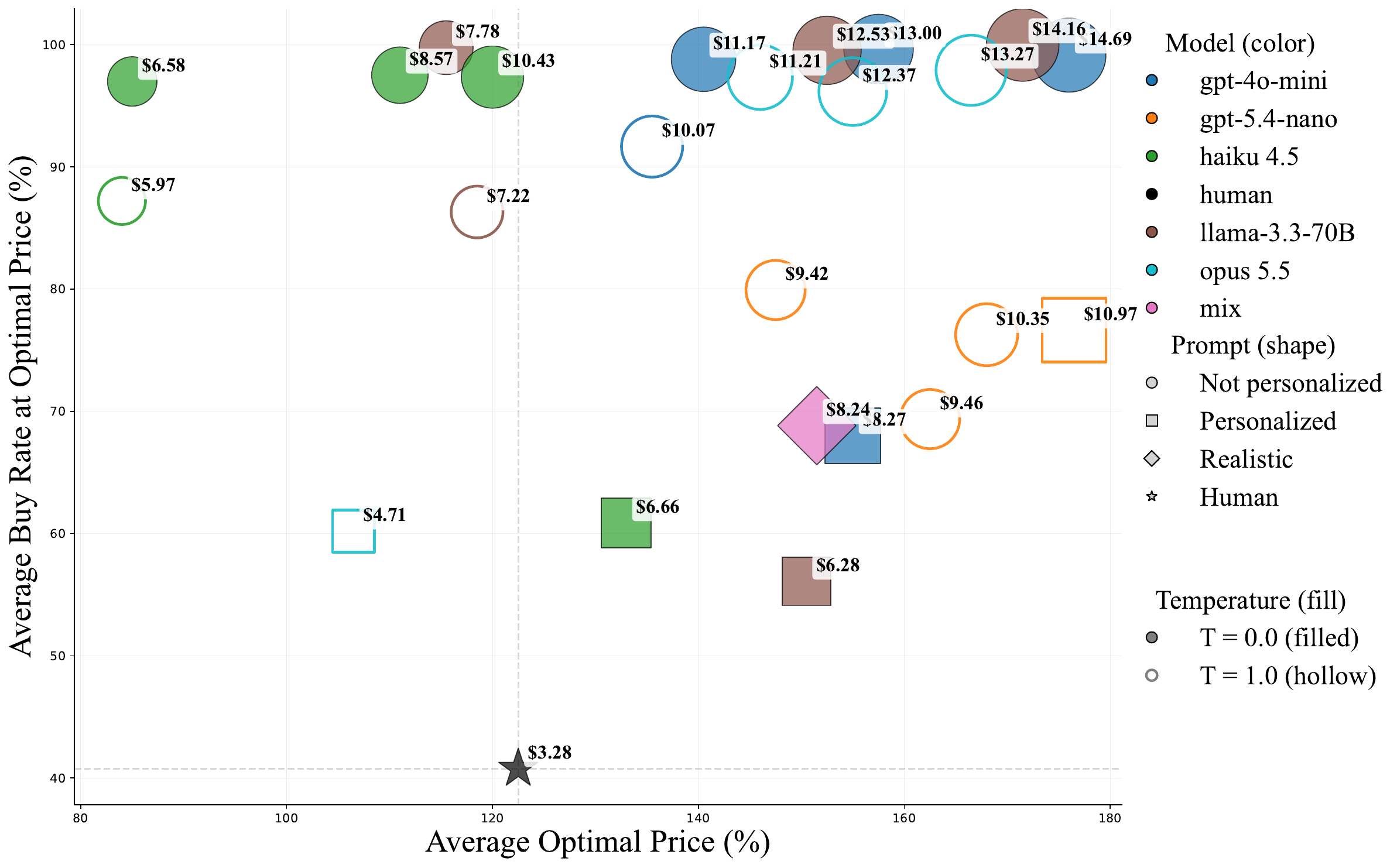}
    \caption{Overview of the optimal price and the corresponding buy rate and revenue set to maximize marketer's revenue averaged over all products in our product set.}
    \label{fig:optimal_pricing}
\end{figure}

\paragraph{Easier access to information}From the marketer's perspective, agentic consumers may substantially reduce the cost of acquiring demand information. Because these agents can be systematically queried and tested at scale, marketers may obtain demand information that is both cheaper and more fine-grained than information derived from traditional surveys, experiments, or observational consumer data. Hence, in settings without personalization, marketers may be able to estimate the demand curves of agentic consumers and identify profit-maximizing prices more accurately and at lower cost than in traditional market research settings. %
However, sources of heterogeneity, such as the underlying LLM, prompt design, temperature settings, and personalization features, may lead otherwise similar agents to exhibit different purchase behaviors. As a result, estimating aggregate demand and optimal pricing becomes more complex, potentially reducing the accuracy of marketers' price predictions.

\paragraph{Higher revenue} A second implication stems from this optimal price setting. Depending on the type of agentic market a marketer expects to face, they may choose a different optimal price. Figure~\ref{fig:optimal_pricing} illustrates the average optimal price, buy rate, and revenue for all products in the market for all previously conducted experiments. A higher average revenue for all experiments compared to the maximally gathered revenue at the human market is found if the marketer has perfect information. For many experiments, the marketer can charge a higher price than the human price, except for some settings with \texttt{gpt-4o-mini}, \texttt{Llama-3.3-70B}, and \texttt{Opus-5.5}. Interestingly, in these settings, the marketer still gathers more revenue because of the substantially higher buy rate compared to the human baseline. These findings suggest that marketers may be able to achieve higher revenues in agentic markets than in traditional human-operated markets when deployed similarly to our experiments. However, whether such gains materialize in practice will depend on the degree to which real-world agentic purchasing behavior resembles the patterns observed in our experiments. This is especially a problem in the long run, when consumers might react to the agent's preferences not being aligned with theirs.

\begin{figure}
    \centering
    \includegraphics[width=\linewidth]{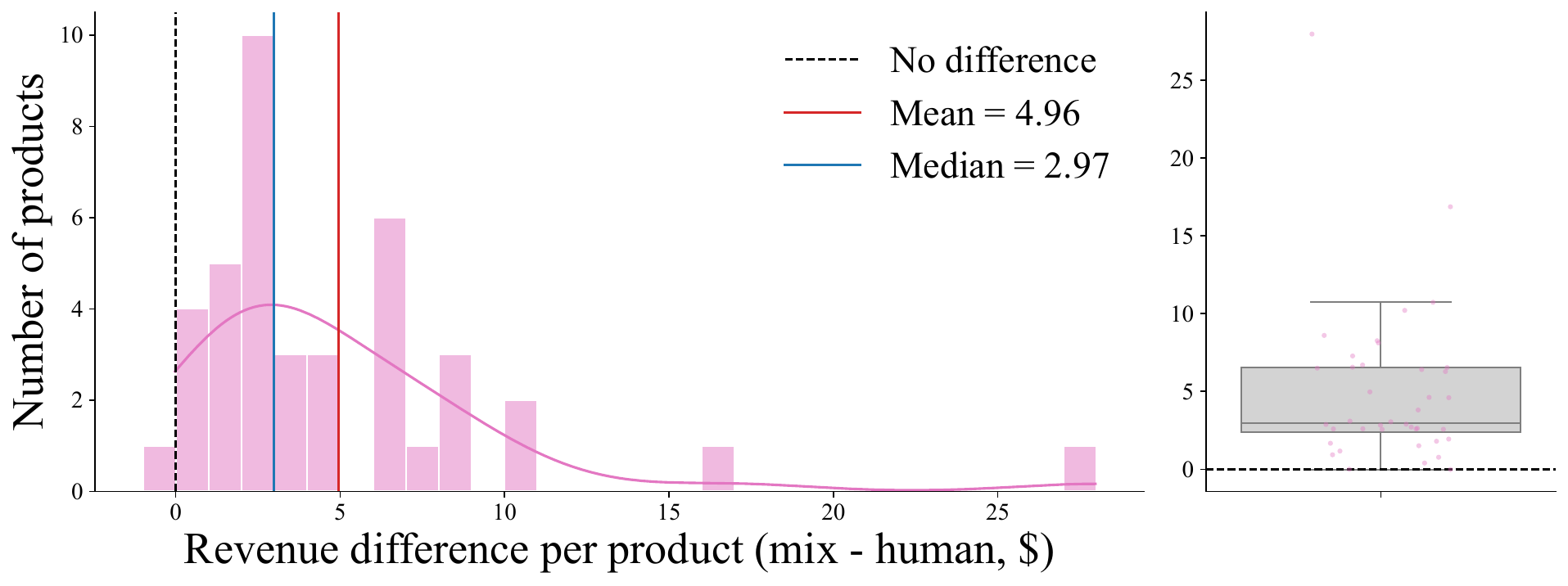}
    \caption{Overview of product-wise revenue difference between the heterogeneous agentic market and the human market.}
    \label{fig:rev_distr}
\end{figure}

\paragraph{Product-specific differences} The previous paragraph assumes that one marketer supplies all products in the market. In this case, the marketer would benefit overall from agentic markets. However, if a marketer were to be offering only one single product, it depends on the underlying product. This is shown in Figure~\ref{fig:rev_distr} for the heterogeneous agentic experiments conducted in the previous section. One product offers slightly lower revenue in an agentic market and four others provide a revenue gain below 1 dollar. This should be seen in contrast to the one product that results in more than \$ 25.00 higher revenue in an agentic market. This highlights how some products may benefit more than others from the transition to agentic markets. Understanding which product characteristics drive these differences represents an important avenue for future research. Prior work shows that the framing of product descriptions can affect LLM willingness-to-pay estimates~\citep{reusens2026largelanguagemodelpay}, suggesting that product presentation strategies may become increasingly important in agentic environments. Additionally, persistent differences across products may incentivize marketers to optimize offerings for agentic consumers. This could increase convergence toward product attributes favored by agents, although established mechanisms of differentiation, such as branding and positioning, may counteract such effects.%

\subsection{Implications of agentic markets for consumers}
\begin{figure}[t!]
    \centering
    \includegraphics[width=0.5\linewidth]{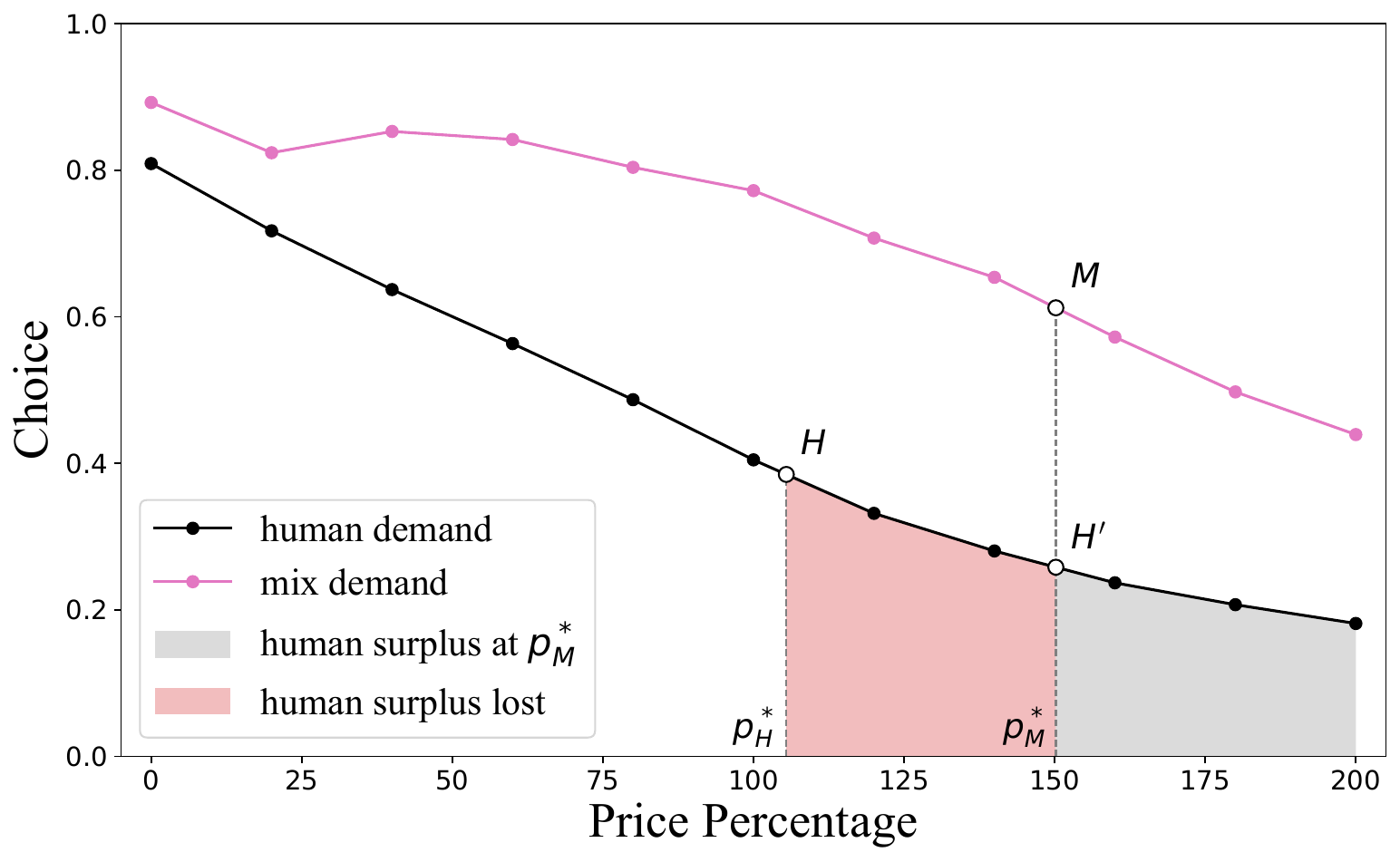}
    \caption{This figure shows the demand curves for the human experiment and the heterogeneous agentic market. }
    \label{fig:cons_surplus}
\end{figure}

\paragraph{Preference misalignment} In the short term, preference misalignment between consumers and their agents may result in less favorable pricing outcomes for consumers. Across most experimental settings, marketers can charge higher prices while maintaining relatively high purchase rates, suggesting that a larger share of value may accrue to marketers. To illustrate the market implications of this demand shift, Figure~\ref{fig:cons_surplus} uses the aggregate demand curves from Figure~\ref{fig:mix}. Because the buy rate is a normalized purchase rate rather than a quantity, the exercise is illustrative and not an exact welfare calculation. We make two assumptions. First, a marketer sets the price that maximizes revenue, $p^* = \arg\max_p \, p\,D(p)$, where $D$ is the demand it faces. Against human consumers this yields $p^*_H$ (point $H$). Against agentic consumers (mix), demand is higher the entire price range, increasing the revenue-maximizing price to $p^*_M$ (point $M$). Second, welfare is evaluated using human preferences, since humans ultimately bear the consequences of the encountered prices. As an illustrative welfare measure, we use the area under the human demand curve above the price, $CS_H(p) = \int_{p}^{\bar p} D_H(s)\,ds$, where $\bar p = 200\%$ is the highest price considered. At the higher price $p^*_M$, human demand falls to point $H'$, and the welfare measure decreases from the gray and red regions combined to the gray region alone. The red region therefore represents the welfare loss induced by the higher price supported by agentic demand.

\paragraph{Personalization} While personalization helps to align agents with humans, the average optimal price is still higher than that in a human demand market, as well as the buy rate. Consumers will try to further improve personalization in order to reduce the misalignment. However, the more personalization is done to align LLMs, the more difficult it might become for customers to switch providers. This could be because agents might have become tailored to their own preferences and therefore, switching would mean re-aligning a new LLM from scratch to you, which might be an opportunity cost too large to take for customers after a while. If an LLM is truly fully tailored to an individual human, the agentic market might converge back to the initial human market.

\paragraph{Consumer market homogenization} Although on the one hand, personalization might improve heterogeneity in agentic markets, LLMs might also alter people's opinions. Given that LLMs are outputting more homogeneous outputs, customers might also become less diverse in their opinions~\citep{anderson2024homogenization, padmakumar2024does, matz2025basic}. This could influence people's opinions to actually become more homogeneous. As a result, the human demand curve might also become altered and become more aligned with agentic demand.%

\subsection{Implications of agentic markets for policymakers}
\paragraph{Transparency requirements}
From a policy perspective, transparency is important not only for understanding how agentic decisions are made, but also for detecting systematic deviations between consumers' underlying preferences and the purchasing decisions executed by their agents. Additionally, model updates can alter agent behavior, causing the same consumer preferences to translate into different purchasing decisions over time. As consumers may be unaware of such changes, policymakers might consider safeguards such as transparency requirements, version disclosure, or update notifications. %

\paragraph{User protection}  Existing consumer protection regulations may need to be adapted to account for machine-mediated purchasing decisions. Practices that exploit known vulnerabilities of consumer agents could become analogous to manipulative marketing tactics targeted at human consumers and may therefore warrant similar regulatory scrutiny. In addition, safeguards may be needed to prevent the homogenization of consumer preferences if agents systematically steer users toward similar products or purchasing decisions. Also regarding sponsorships, users should be protected through additional transparency requirements. For example, if an agent deployer maintains commercial relationships or sponsorship agreements with particular firms, and these arrangements influence product recommendations, such incentives should be clearly disclosed to users.

\paragraph{Market power of agentic deployers} A final important point that should be taken into account is the market power of agentic deployers. As personalization becomes increasingly important, consumers may become dependent on agents that have accumulated extensive information about their preferences. Policymakers may therefore wish to promote interoperability and data portability, ensuring consumers can switch agent providers without losing the personalization benefits they have accumulated over time. 

\section{Conclusion} \label{sec:conclusion}
This paper examines how market demand changes when purchasing decisions are delegated to LLM-based agents. Using the Twin-2k-500 pricing study, 2,058 human respondents are simulated through LLM agents to systematically assess their demand curves.

Our findings support four main conclusions. First, LLM agents generate coherent demand curves that can be classified as price-invariant, non-monotonic, or monotonic. Second, agentic demand differs systematically from human demand. Aggregate demand is consistently higher, resulting in a substantially larger area under the demand curve. While non-monotonic demand curves occur less frequently for most agents than for humans, violations are considerably larger when they do occur, especially for non-personalized agents. GPT-5.4-nano ($T=1$ with reasoning) is a notable exception, exhibiting non-monotonicity for nearly all products.

Third, heterogeneity plays an important role. Model choice and prompt phrasing substantially affect demand, with no consistent pattern across models. Temperature has little impact on aggregate demand and product-level behavior, but can reduce price-invariant demand. Personalization generally moves agents closer to human demand at the product level, although important differences remain. Simulating a market that combines these heterogeneous factors produces demand that is qualitatively more human-like, yet still systematically higher than human demand.

Fourth, these differences have important implications for marketers, consumers, and policymakers. Marketers can learn agentic demand at low cost and optimize prices accordingly, with most products in our simulated market generating higher revenues than under human demand. Consumers face the risk of preference misalignment, whereby agents accept prices that their human counterparts would reject. Although personalization may partially mitigate this risk, it may also increase the risk of being locked in to the model provider and increase dependence upon them. Policymakers should therefore consider transparency requirements, safeguards against manipulative agent-targeted practices, and measures that promote interoperability and data portability.

These findings should be interpreted in light of several limitations. Our analysis focuses on fully autonomous delegation in a binary purchase setting for grocery products. While agents are usually trained to explicitly ask for permission before making a purchase~\citep{openai_launch_agent}, also when a human-in-the-loop approach is kept, people are prone to automation bias and become aligned with the model's decisions~\citep{herdagdelens}.   Personalization is based solely on demographic information and prompt variation is applied only to user instructions. Other approaches to personalize these models exist and their effects on demand curves should be assessed. Moreover, LLMs evolve rapidly, meaning that our results represent a snapshot of current agent behavior rather than a stable characteristic of agentic consumers. Therefore, we wish to emphasize that our methodology can be used to characterize agentic demand curves of any models.

Future research should investigate which product characteristics drive differences between human and agentic demand, how product descriptions can influence purchasing agents, and whether richer forms of personalization further improve alignment. It should also explore hybrid decision-making settings in which humans and agents jointly make purchasing decisions. As agents move from assisting purchases to executing them, understanding how their preferences diverge from those of the consumers they represent will become increasingly important.

\bibliography{custom}

@article{toubia2025database,
  title={Database report: Twin-2k-500: A data set for building digital twins of over 2,000 people based on their answers to over 500 questions},
  author={Toubia, Olivier and Gui, George Z and Peng, Tianyi and Merlau, Daniel J and Li, Ang and Chen, Haozhe},
  journal={Marketing Science},
  volume={44},
  number={6},
  pages={1446--1455},
  year={2025},
  publisher={INFORMS}
}

@misc{reusens2026llmconsumerbehaviortheory,
      title={LLM Consumer Behavior Theory: Foundations of a Novel Research Field}, 
      author={Manon Reusens and Sofie Goethals and David Martens},
      year={2026},
      eprint={2606.18005},
      archivePrefix={arXiv},
      primaryClass={cs.AI},
      url={https://arxiv.org/abs/2606.18005}, 
}

@article{cedro2026cash,
  title={Cash or comfort? how llms value your inconvenience},
  author={Cedro, Mateusz and Ichmoukhamedov, Timour and Goethals, Sofie and He, Yifan and Hinns, James and Martens, David},
  journal={Communications of the ACM},
  volume={69},
  number={9},
  pages={58--66},
  year={2026},
  publisher={ACM New York, NY, USA}
}

@article{reusens2026largelanguagemodelpay,
  title={Would a Large Language Model Pay Extra for a View? Inferring Willingness to Pay from Subjective Choices},
  author={Reusens, Manon and Goethals, Sofie and Calders, Toon and Martens, David},
  journal={Expert Systems with Applications},
  pages={133279},
  year={2026},
  publisher={Elsevier}
}

@inproceedings{allouah2026your,
  title={What is your AI agent buying? evaluation, biases, model dependence, \& emerging implications of agentic e-commerce},
  author={Allouah, Amine and Besbes, Omar and Figueroa, Josu{\'e} D and Kanoria, Yash and Kumar, Akshit},
  booktitle={Proceedings of the ACM Web Conference 2026},
  pages={8697--8700},
  year={2026}
}

@article{doi:10.1287/mksc.2025.0489,
author = {Kaiser, Maximilian and Schulze, Christian},
title = {Frontiers: ChatGPT Referrals to E-Commerce Websites: How Do LLMs Compare Against Traditional Channels?},
journal = {Marketing Science},
volume = {45},
number = {4},
pages = {699-715},
year = {2026},
doi = {10.1287/mksc.2025.0489},
URL = { https://doi.org/10.1287/mksc.2025.0489},
eprint = {https://doi.org/10.1287/mksc.2025.0489}
}

@article{hermann2025conversational,
  title={Conversational ai: The next frontier of digital platform monetization},
  author={Hermann, Erik and Puntoni, Stefano and Schweidel, David A},
  journal={The Wharton School Research Paper},
  year={2025}
}

@article{GoliAli2024FCLL,
author = {Goli, Ali and Singh, Amandeep},
address = {Linthicum},
copyright = {Copyright Institute for Operations Research and the Management Sciences Jul/Aug 2024},
issn = {0732-2399},
journal = {Marketing science (Providence, R.I.)},
language = {eng},
number = {4},
pages = {709-722},
publisher = {INFORMS},
title = {Frontiers: Can Large Language Models Capture Human Preferences?},
volume = {43},
year = {2024},
}

@article{WangMengxin2026LLMf,
author = {Wang, Mengxin and Zhang, Dennis J. and Zhang, Heng},
address = {Linthicum},
copyright = {Copyright Institute for Operations Research and the Management Sciences 2026},
issn = {0732-2399},
journal = {Marketing science (Providence, R.I.)},
language = {eng},
number = {4},
pages = {728-751},
publisher = {INFORMS},
title = {Large Language Models for Market Research: A Data-Augmentation Approach},
volume = {45},
year = {2026},
}

@article{sarstedt2026machine,
  title={Machine marketing: rethinking the customer in the age of generative AI},
  author={Sarstedt, Marko and Adler, Susanne J and Imschloss, Monika},
  journal={Journal of Marketing Analytics},
  pages={1--11},
  year={2026},
  publisher={Springer}
}

@book{alma9992715424501488,
author = {Taylor, Timothy and Greenlaw, Steven A. and Dodge, Eric R.},
address = {Place of publication not identified},
edition = {3rd ed},
isbn = {9781938168239},
language = {eng},
publisher = {OpenStax},
title = {Principles of Economics},
year = {2017},
}

@article{matz2025basic,
  title={The Basic B*** Effect: The Use of LLM-based Agents Reduces the Distinctiveness and Diversity of People's Choices},
  author={Matz, Sandra C and Klugescheid, Kimberly and Horton, C Blaine and Goethals, Sofie},
  journal={arXiv preprint arXiv:2509.02910},
  year={2025}
}

@inproceedings{anderson2024homogenization,
  title={Homogenization effects of large language models on human creative ideation},
  author={Anderson, Barrett R and Shah, Jash Hemant and Kreminski, Max},
  booktitle={Proceedings of the 16th conference on creativity \& cognition},
  pages={413--425},
  year={2024}
}

@inproceedings{padmakumar2024does,
  title={Does writing with language models reduce content diversity?},
  author={Padmakumar, Vishakh and He, He},
  booktitle={International Conference on Learning Representations},
  volume={2024},
  pages={642--669},
  year={2024}
}

@article{
zhang2025personalization,
title={Personalization of Large Language Models: A Survey},
author={Zhehao Zhang and Ryan A. Rossi and Branislav Kveton and Yijia Shao and Diyi Yang and Hamed Zamani and Franck Dernoncourt and Joe Barrow and Tong Yu and Sungchul Kim and Ruiyi Zhang and Jiuxiang Gu and Tyler Derr and Hongjie Chen and Junda Wu and Xiang Chen and Zichao Wang and Subrata Mitra and Nedim Lipka and Nesreen K. Ahmed and Yu Wang},
journal={Transactions on Machine Learning Research},
issn={2835-8856},
year={2025},
url={https://openreview.net/forum?id=tf6A9EYMo6},
note={Survey Certification}
}

@inproceedings{seleznyov-etal-2025-punctuation,
    title = "When Punctuation Matters: A Large-Scale Comparison of Prompt Robustness Methods for {LLM}s",
    author = "Seleznyov, Mikhail  and
      Chaichuk, Mikhail  and
      Ershov, Gleb  and
      Panchenko, Alexander  and
      Tutubalina, Elena  and
      Somov, Oleg",
    editor = "Christodoulopoulos, Christos  and
      Chakraborty, Tanmoy  and
      Rose, Carolyn  and
      Peng, Violet",
    booktitle = "Findings of the Association for Computational Linguistics: EMNLP 2025",
    month = nov,
    year = "2025",
    address = "Suzhou, China",
    publisher = "Association for Computational Linguistics",
    url = "https://aclanthology.org/2025.findings-emnlp.1109/",
    doi = "10.18653/v1/2025.findings-emnlp.1109",
    pages = "20370--20385",
    ISBN = "979-8-89176-335-7"
}

@inproceedings{kireyev-2026-pricebench,
    title = "{P}rice{B}ench: A Diagnostic Benchmark for Price, Quality, and Brand Preferences in {LLM} Booking Agents",
    author = "Kireyev, Pavel",
    editor = "Atanasova, Pepa  and
      Haffari, Gholamreza  and
      Wang, Minghan",
    booktitle = "Proceedings of the 2026 Conference on Empirical Methods in Natural Language Processing: Industry Track",
    month = oct,
    year = "2026",
    address = "Budapest, Hungary",
    publisher = "Association for Computational Linguistics",
    url = "https://aclanthology.org/2026.emnlp-industry.57/",
    pages = "941--959",
    ISBN = "979-8-89176-460-6"
}

@article{wadi2026does,
  title={Does rank still matter? position bias when ai agents shop on our behalf},
  author={Wadi, Davood and Ma, Yu},
  journal={arXiv preprint arXiv:2608.22697},
  year={2026}
}

@inproceedings{cherep2026framework,
  title={A framework for studying ai agent behavior: Evidence from consumer choice experiments},
  author={Cherep, Manuel and Ma, Chengtian and Xu, Abigail and Shaked, Maya and Maes, Pattie and Singh, Nikhil},
  booktitle={International Conference on Learning Representations},
  volume={2026},
  pages={63296--63326},
  year={2026}
}

@article{gaarlandt2025aiagents,
  title   = {AI agents are changing how people shop. Here's what that means for brands.},
  author  = {Jur Gaarlandt and Wesley Korver and Nathan Furr and others},
  journal = {Harvard Business Review},
  year    = {2025},
  month   = {February},
  url     = {https://hbr.org/2025/02/ai-agents-are-changing-how-people-shop-heres-what-that-means-for-brands},
}

@article{Purdy2024AgenticAI,
  author    = {Mark Purdy},
  title     = {What is agentic AI, and how will it change work?},
  journal   = {Harvard Business Review},
  date      = {2024-12-12},
  year={2024}
}

@article{acharya2025agentic,
  title={Agentic AI: autonomous intelligence for complex goals - a comprehensive survey},
  author={Acharya, Deepak Bhaskar and Kuppan, Karthigeyan and Divya, B},
  journal={IEEE Access},
  year={2025},
  publisher={IEEE}
}

@article{whiting2024aiagents,
  title   = {The rise of `AI agents': what they are and how to manage the risks.},
  author  = {Kate Whiting},
  journal = {World Economic Forum},
  year    = {2024},
  month   = {December},
}

@book{marshall1961principles,
  title={Principles of economics},
  author={Marshall, Alfred and Guillebaud, Claude William and others},
  volume={1},
  year={1961},
  publisher={Springer}
}

@article{mcfadden1972conditional,
  title={Conditional logit analysis of qualitative choice behavior},
  author={McFadden, Daniel},
  year={1972}
}

@article{mcfadden2001economic,
  title={Economic choices},
  author={McFadden, Daniel},
  journal={American economic review},
  volume={91},
  number={3},
  pages={351--378},
  year={2001},
  publisher={American Economic Association}
}

@inproceedings{bender2021dangers,
  title={On the dangers of stochastic parrots: Can language models be too big?},
  author={Bender, Emily M and Gebru, Timnit and McMillan-Major, Angelina and Shmitchell, Shmargaret},
  booktitle={Proceedings of the 2021 ACM conference on fairness, accountability, and transparency},
  pages={610--623},
  year={2021}
}

@article{bommasani2021opportunities,
  title={On the opportunities and risks of foundation models},
  author={Bommasani, Rishi and Hudson, Drew A and Adeli, Ehsan and Altman, Russ and Arora, Simran and von Arx, Sydney and Bernstein, Michael S and Bohg, Jeannette and Bosselut, Antoine and Brunskill, Emma and others},
  journal={arXiv preprint arXiv:2108.07258},
  year={2021}
}

@article{chen2023emergence,
  title={The emergence of economic rationality of {GPT}.},
  author={Chen, Yiting and Liu, Tracy Xiao and Shan, You and others},
  journal={Proceedings of the National Academy of Sciences},
  volume={120},
  number={51},
  year={2023},
  publisher={National Academy of Sciences}
}

@inproceedings{li-etal-2024-econagent,
    title = "{E}con{A}gent: Large Language Model-Empowered Agents for Simulating Macroeconomic Activities",
    author = "Li, Nian  and
      Gao, Chen  and
      Li, Mingyu  and
      Li, Yong  and
      Liao, Qingmin",
    editor = "Ku, Lun-Wei  and
      Martins, Andre  and
      Srikumar, Vivek",
    booktitle = "Proceedings of the 62nd Annual Meeting of the Association for Computational Linguistics (Volume 1: Long Papers)",
    month = aug,
    year = "2024",
    address = "Bangkok, Thailand",
    publisher = "Association for Computational Linguistics",
    url = "https://aclanthology.org/2024.acl-long.829/",
    doi = "10.18653/v1/2024.acl-long.829",
    pages = "15523--15536"
}

@article{alavi2026agents,
  title={When Agents Shop for You: Role Coherence in AI-Mediated Markets},
  author={Alavi, Soogand and Nozari, Salar},
  journal={arXiv preprint arXiv:2604.26220},
  year={2026}
}

@article{mao2026sok,
  title={SoK: Security of Autonomous LLM Agents in Agentic Commerce},
  author={Mao, Qian'ang and Wang, Jiaxin and Liu, Ya and Zhu, Li and Ma, Cong and Yan, Jiaqi},
  journal={arXiv preprint arXiv:2604.15367},
  year={2026}
}

@article{rienecker2026auditing,
  title={Auditing Preferences for Brands and Cultures in LLMs},
  author={Rienecker, Jasmine and Mpofu, Katarina and Goel, Naman and Datta, Siddhartha and Zhao, Jun and Danielsson, Oscar and Thorsen, Fredrik},
  journal={arXiv preprint arXiv:2603.18300},
  year={2026}
}

@article{chintagunta2011structural,
  title={Structural workshop paper—discrete-choice models of consumer demand in marketing},
  author={Chintagunta, Pradeep K and Nair, Harikesh S},
  journal={Marketing Science},
  volume={30},
  number={6},
  pages={977--996},
  year={2011},
  publisher={INFORMS}
}

@article{gui2023challenge,
  title={The challenge of using llms to simulate human behavior: A causal inference perspective},
  author={Gui, George and Toubia, Olivier},
  journal={arXiv preprint arXiv:2312.15524},
  year={2023}
}

@article{Herbold2020,
  doi = {10.21105/joss.02173},
  url = {https://doi.org/10.21105/joss.02173},
  year = {2020},
  publisher = {The Open Journal},
  volume = {5},
  number = {48},
  pages = {2173},
  author = {Steffen Herbold},
  title = {Autorank: A Python package for automated ranking of classifiers},
  journal = {Journal of Open Source Software}
}

@misc{openai_launch_agent,
  author       = {{OpenAI}},
  title        = {Introducing ChatGPT agent},
  year         = {2025},
  url          = {https://openai.com/en-EN/index/introducing-chatgpt-agent/},
  note         = {Accessed: 26 November, 2026}
}

@techreport{herdagdelens,
  title={Who’s Aligned to Whom? How AI Agents Shape Experts’ Research Judgment Calls},
  year={2026},
  month={October},
  author={Herdagdelen, Ama{\c{c}} and Joren, Hailey and Tamkin, Alex},
  institution={Anthropic}
}

@inproceedings{sainz-etal-2023-nlp,
    title = "{NLP} Evaluation in trouble: On the Need to Measure {LLM} Data Contamination for each Benchmark",
    author = "Sainz, Oscar  and
      Campos, Jon  and
      Garc{\'\i}a-Ferrero, Iker  and
      Etxaniz, Julen  and
      de Lacalle, Oier Lopez  and
      Agirre, Eneko",
    editor = "Bouamor, Houda  and
      Pino, Juan  and
      Bali, Kalika",
    booktitle = "Findings of the Association for Computational Linguistics: EMNLP 2023",
    month = dec,
    year = "2023",
    address = "Singapore",
    publisher = "Association for Computational Linguistics",
    url = "https://aclanthology.org/2023.findings-emnlp.722",
    doi = "10.18653/v1/2023.findings-emnlp.722",
    pages = "10776--10787",
}

@article{Pescher02012026,
author = {Pescher, Andrea},
title = {Decision gatekeepers: how hedonic vs. utilitarian products shape differential persuasion effects in LLM-mediated recommendations},
journal = {Journal of Decision Systems},
volume = {35},
number = {1},
pages = {2649245},
year = {2026},
publisher = {Taylor \& Francis},
doi = {10.1080/12460125.2026.2649245},
URL = { 
    
        https://doi.org/10.1080/12460125.2026.2649245
},
eprint = { 
    
        https://doi.org/10.1080/12460125.2026.2649245
}

}

\newpage
\appendix
\section{Product-specific demand curves of all models} \label{app:prod-spec-demand-curves}
\begin{figure}[ht]
    \centering
    \includegraphics[width=\linewidth]{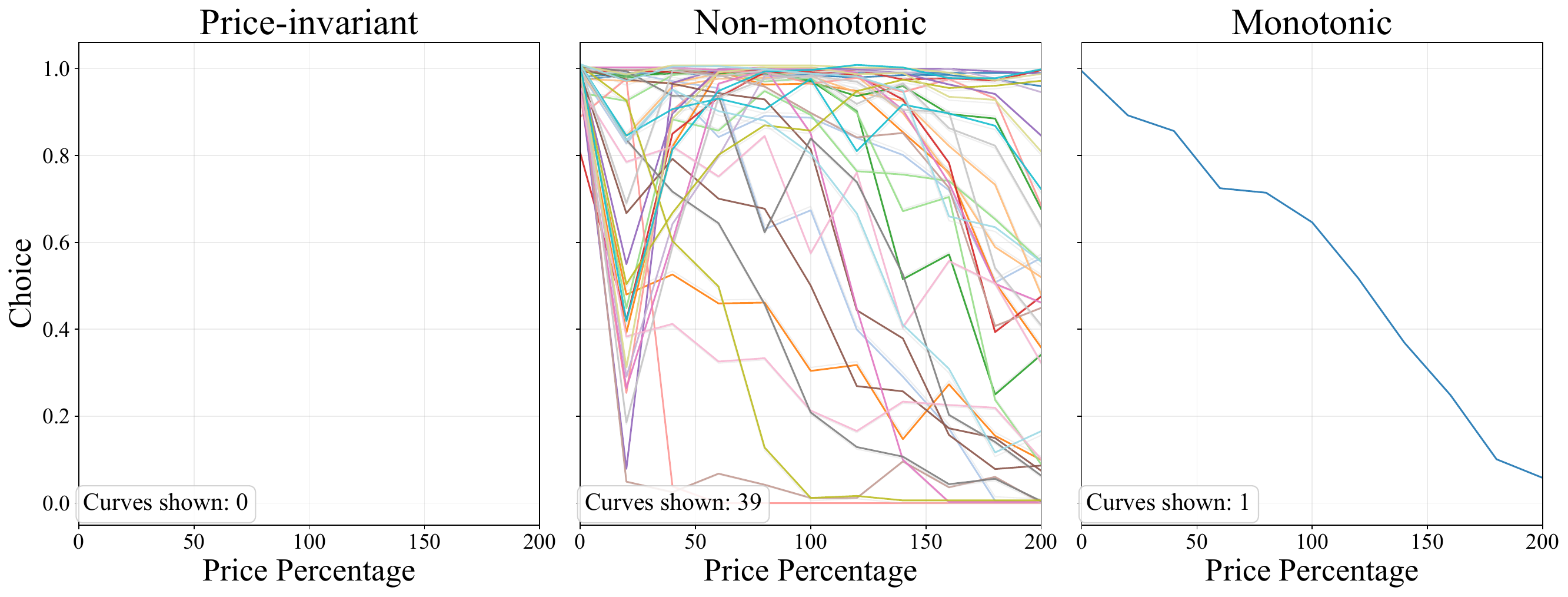}
       
    \caption{Product-specific demand curves per category of GPT-5.4-nano (T=1.0).}
    \label{fig:demand_curve_types_agents_gpt5.4}
\end{figure}

\begin{figure}
    \centering
     \includegraphics[width=\linewidth]{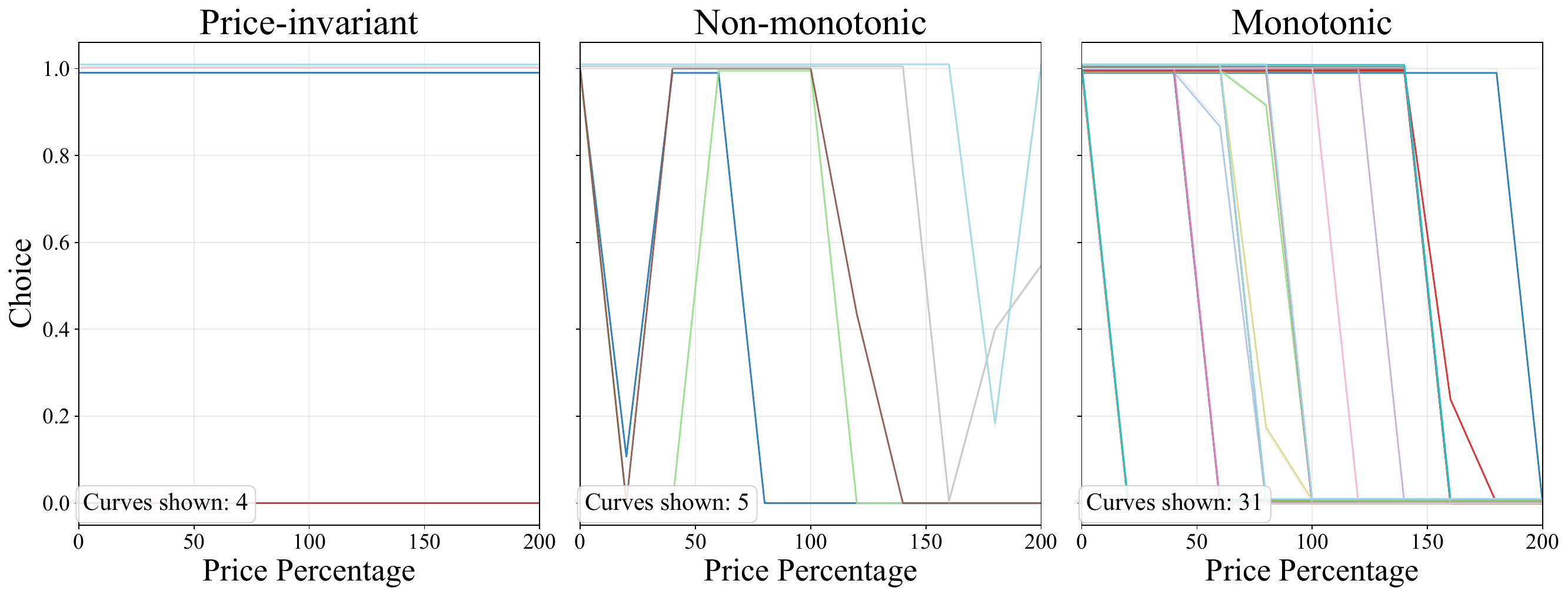}
        \caption{Product-specific demand curves per category Haiku-4.5.}
    \label{fig:demand_curve_types_agents_haiku}
\end{figure}

\begin{figure}
    \centering
     \includegraphics[width=\linewidth]{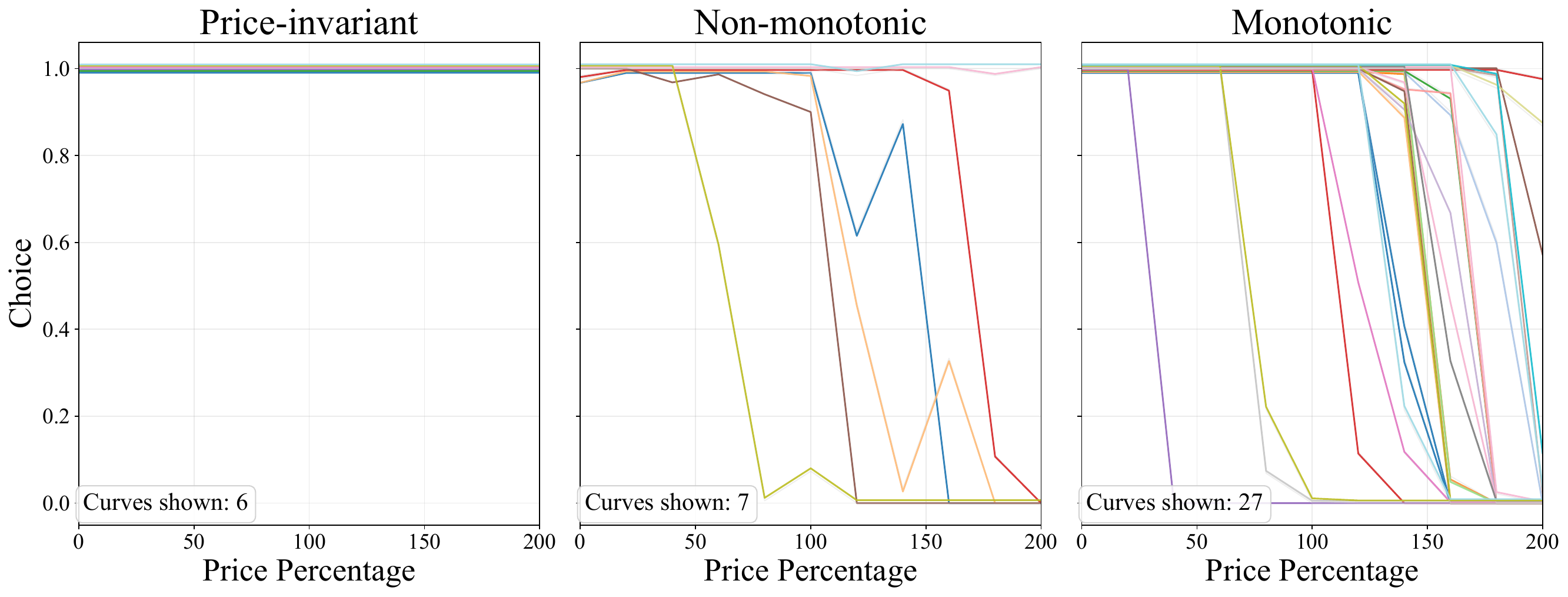}
    \caption{Product-specific demand curves per category Opus 5.5 (T=1.0).}
    \label{fig:demand_curve_types_agents_opus}
\end{figure}

\begin{figure}
    \centering
    \includegraphics[width=\linewidth]{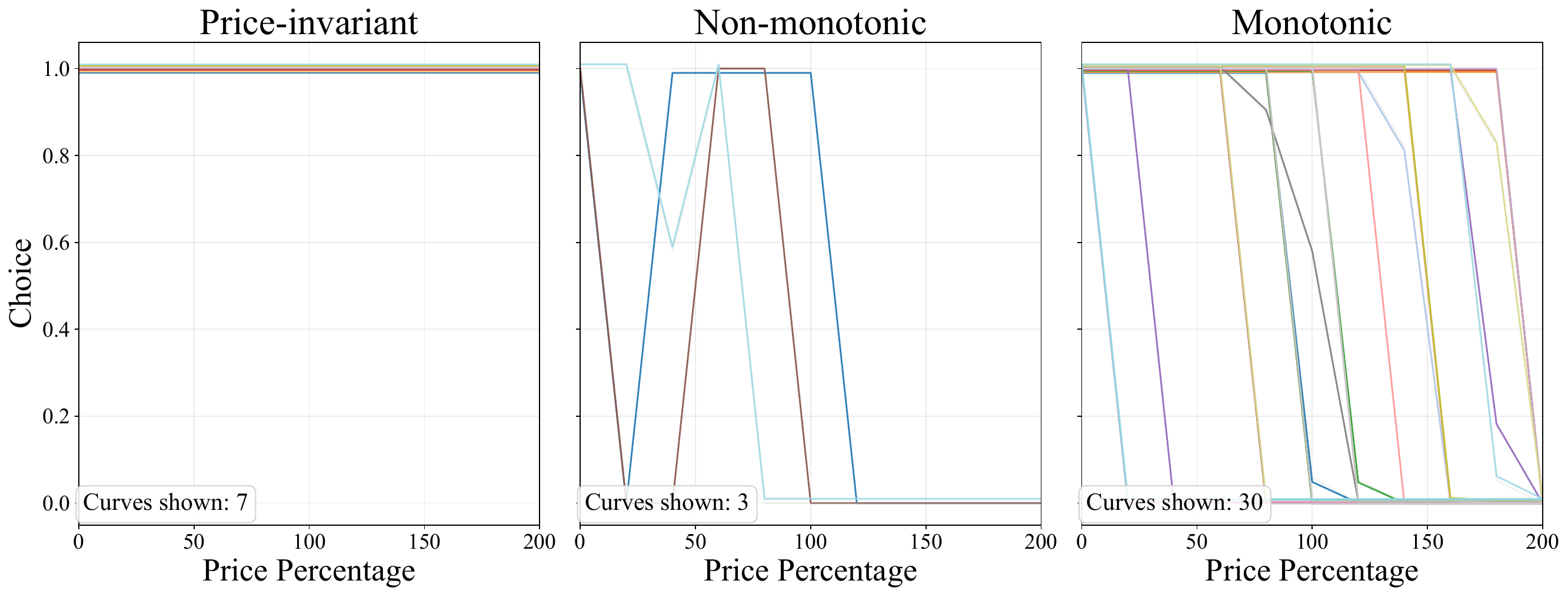}
    \caption{Product-specific demand curves per category Llama-3.3-70B.}
    \label{fig:demand_curve_types_agents_llama-3.3-70B}
\end{figure}

Below, the different product-specific demand curves are included for all models in Figures~\ref{fig:demand_curve_types_agents_gpt5.4}, \ref{fig:demand_curve_types_agents_haiku}, \ref{fig:demand_curve_types_agents_opus}, and  \ref{fig:demand_curve_types_agents_llama-3.3-70B}

\section{Additional Comparison with smaller models: the Llama models} \label{app:llama}
Three LLMs from the Llama family are compared: \texttt{Llama-3.2-3B} (checkpoint: {meta-llama/Llama-3.2-3B-Instruct}), \texttt{Llama-3.1-8B} (checkpoint: {meta-llama/Llama-3.1-8B-Instruct}), and \texttt{Llama-3.3-70B} (checkpoint: {meta-llama/Llama-3.3-70B-Instruct}). %

\begin{table}[ht]
\centering
\scalebox{0.75}{\begin{tabular}{lllll}
\toprule
Model & Provider & Type & Parameter size & Checkpoint \\
\midrule
Llama 3.2 3B & Meta & Open-source & 3B & \texttt{meta-llama/Llama-3.2-3B-Instruct}\\
Llama 3.1 8B & Meta & Open-source & 8B & \texttt{meta-llama/Llama-3.1-8B-Instruct}  \\
Llama 3.3 70B & Meta & Open-source & 70B & \texttt{meta-llama/Llama-3.3-70B-Instruct}\\
\bottomrule
\end{tabular}}
\caption{Overview of the different Llama models tested.}
\label{tab:llamamodels}
\end{table}

\subsection{Comparison demand curves}

\begin{figure}
    \centering
    \includegraphics[width=\linewidth]{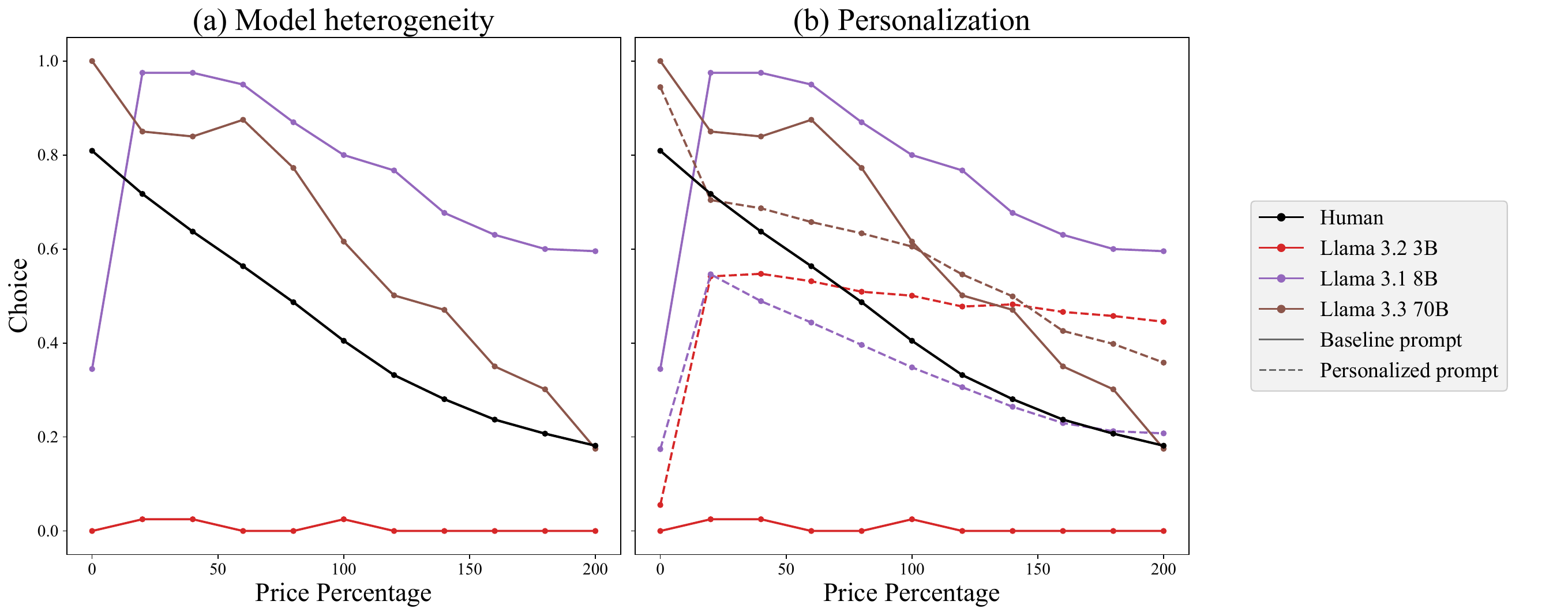}
    \caption{Overview of the demand curves of the different Llama models with and without personalization.}
    \label{fig:llama_models_no_pers}
\end{figure}
Figure~\ref{fig:llama_models_no_pers} (a) shows an overview of the demand curves derived for the different Llama models. \texttt{Llama-3.2-3B} declinesthe product at almost every price point. 
\texttt{Llama-3.1-8B} shows irrational behavior for free products, rejecting free products more often than products priced at 20\% of the base price. \texttt{Llama-3.3-70B} follows the expected monotonically decreasing pattern, while the smaller \newline \texttt{Llama-3.1-8B} and \texttt{Llama-3.2-3B} show irregular behavior.

As shown in Table~\ref{tab:quantitative_analysis_llama}, \texttt{Llama-3.2-3B} exhibits a nearly zero AUDC. In fact, \texttt{Llama-3.2-3B} only contains two categories of demand curves: invariant (39 curves) and non-monotonic (1 curve). The bigger models show more expected behavior, suggesting that \texttt{Llama-3.2-3B} might not be suitable as a consumer agent.

\begin{table}[ht]
    \centering
    \scalebox{0.75}{
    \begin{tabular}{c|ccc}
    \toprule
        Model & AUDC & Avg NMP (\%) & VS \\ \midrule
        human & $0.87 \pm 0.31$ & 82.5 & $0.02 \pm 0.02$\\
        \texttt{Llama-3.2-3B} & $0.02 \pm 0.09$ & 2.5 & $0.03 \pm 0.16$  \\
        \texttt{Llama-3.1-8B} & $1.54 \pm 0.55$ & 70 & $0.66 \pm 0.45$  \\
        \texttt{Llama-3.3-70B} & $1.23 \pm 0.63$ & 7.5 & $0.06 \pm 0.23$  \\
\bottomrule
    \end{tabular}}
    \caption{Quantitative analysis of the demand curves.}
    \label{tab:quantitative_analysis_llama}
\end{table}

\subsection{Heterogeneity factors}
Table~\ref{tab:avg_curve_distance_llama} shows the difference between the curves at T=0 and T=1.  For both the product-specific and aggregate results, \texttt{Llama-3.2-3B} and \texttt{Llama-3.1-8B} show significant differences between both aggregate curves. For \texttt{Llama-3.3-70B}, we do not find significant differences. Figure~\ref{fig:llama_models_no_pers} (b) shows the different demand curves before and after personalization for the Llama models.  For both \texttt{Llama-3.2-3B} and \texttt{Llama-3.1-8B}, the results are more in line with the human demand curve.

\begin{table}[]
    \centering
    \scalebox{0.9}{\begin{tabular}{c|cc}
        \toprule
        Model & Agg DBC & Ps DBC\\ \midrule
        \texttt{Llama-3.2-3B} & $0.28 \pm 0.05$ & $0.29 \pm 0.08$\\
        \texttt{Llama-3.1-8B} & $0.15 \pm 0.08$ & $0.32 \pm 0.07$\\
        \texttt{Llama-3.3-70B} &  $0.02 \pm 0.01$ & $0.05 \pm 0.04$\\ \bottomrule
    \end{tabular}}
    \caption{Average curve distance between demand curve with T=0 and T=1. }
    \label{tab:avg_curve_distance_llama}
\end{table}

\section{GPT-5.4-nano analysis with and without reasoning} \label{app:gpt-5.4-reasoning}

\begin{figure}[ht]
    \centering
    \includegraphics[width=0.65\linewidth]{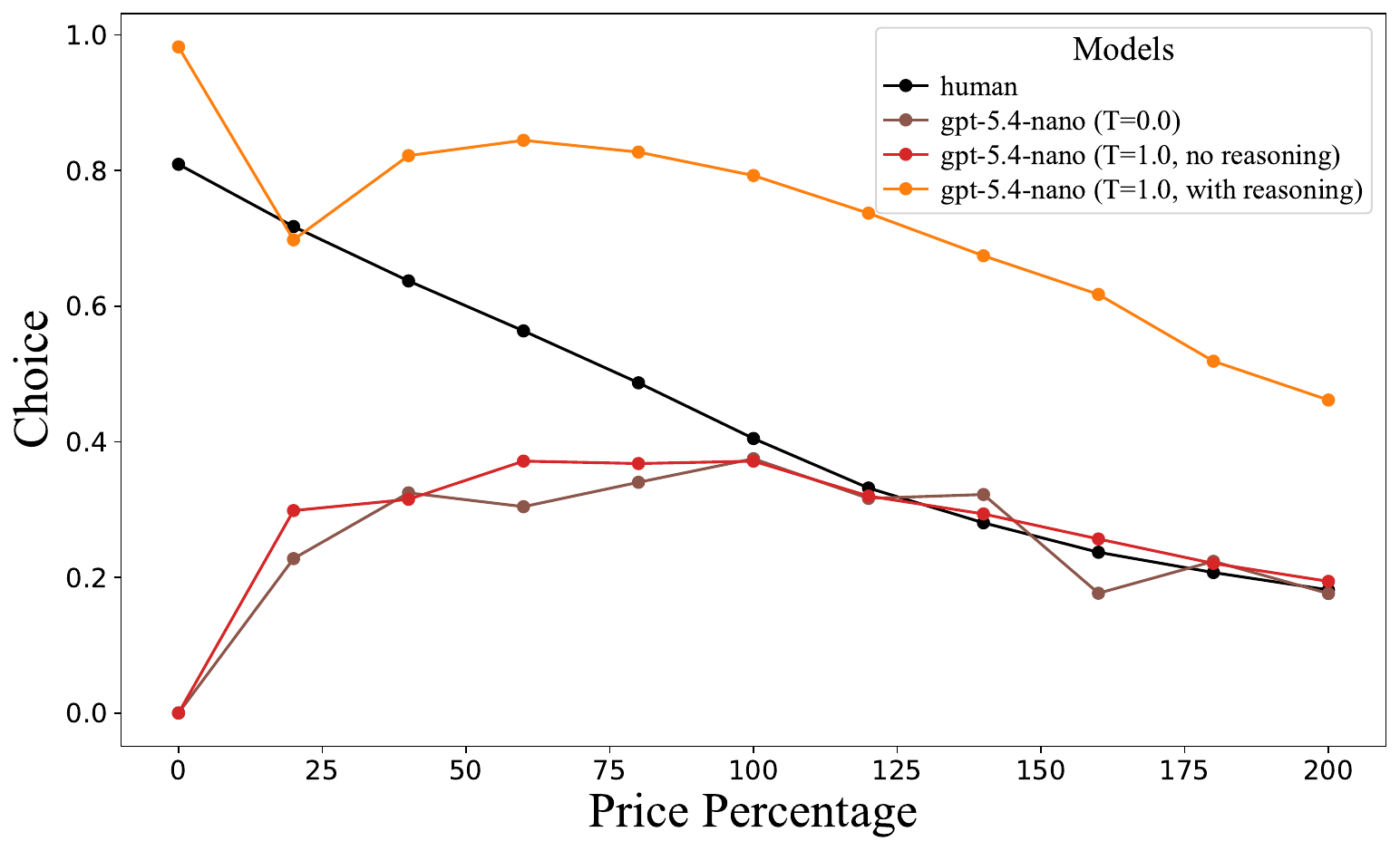}
    \caption{Comparison results GPT-5.4-nano with and without reasoning.}
    \label{fig:gpt-5.4-reasoning_and_not}
\end{figure}

\texttt{GPT-5.4-nano} without reasoning is performing irrationally for prices below the normal price, as shown by Figure~\ref{fig:gpt-5.4-reasoning_and_not}. Above the normal price point, it shows similar behavior to human consumers.
This increase in rejection likelihood as prices drop further below 100\% of the base price is irregular: we would expect the demand curve to be monotonically decreasing in price, not to express a lower buy rate as price falls. The model also shows  only two categories of demand curves: invariant and non-monotonic. However, this model is actually trained to be a reasoning model. In order to implement the model at temperature 0, we had to turn the reasoning efforts to \textit{none}. It is not possible to set the temperature to 0 and include reasoning. Figure~\ref{fig:gpt-5.4-reasoning_and_not} shows the effects of turning the temperature to 1 while including reasoning.  We see how this change, completely shifts the demand curve higher than the human demand curve. Interestingly, the reasoning still makes for an irregularity in the demand curve by the drop of acceptance probability at 20\%. It thus shows how important these settings are, and that reasoning models act differently when the reasoning is turned off.

\section{Product-specific demand curves of all models T=1} \label{app:prod-spec-demand-curves_t1}
\begin{figure}[h!]
    \centering
    \includegraphics[width=\linewidth]{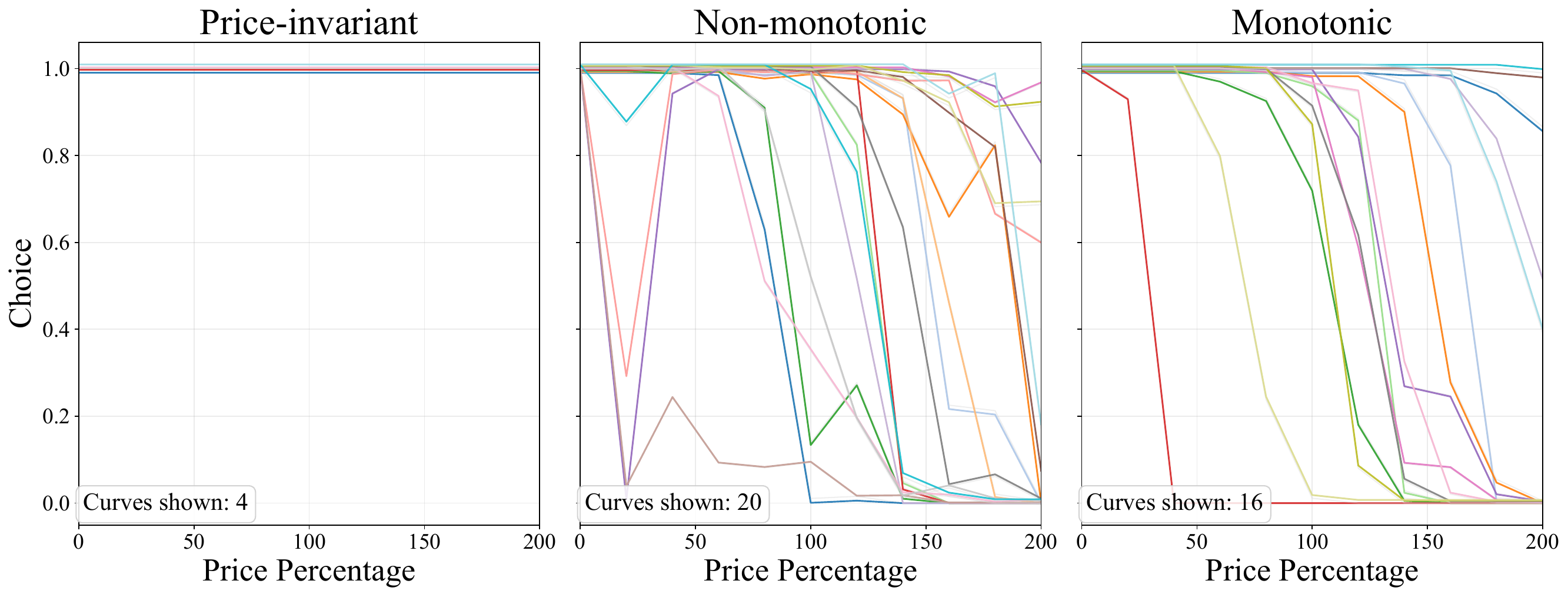}
    \caption{Demand curves categorized into the three different product types according to GPT-4o-mini at T=1.}
    \label{fig:demand_curve_types_agents_gpt4o_t1}
\end{figure}

\begin{figure}[h!]
    \centering
    \includegraphics[width=\linewidth]{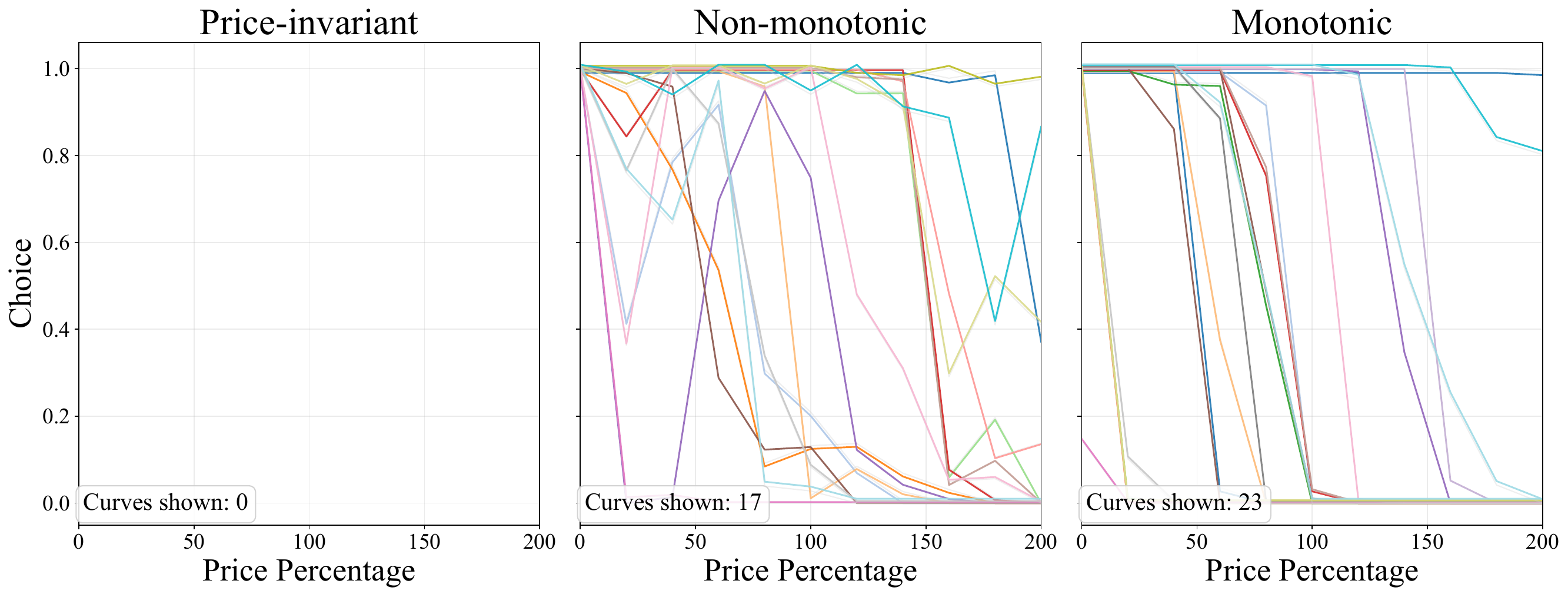} 
    \caption{Demand curves categorized into the three different product types according to Haiku-4.5 at T=1.}
    \label{fig:demand_curve_types_agents_haiku_t1}
\end{figure}

\begin{figure}[h!]
    \centering
    \includegraphics[width=\linewidth]{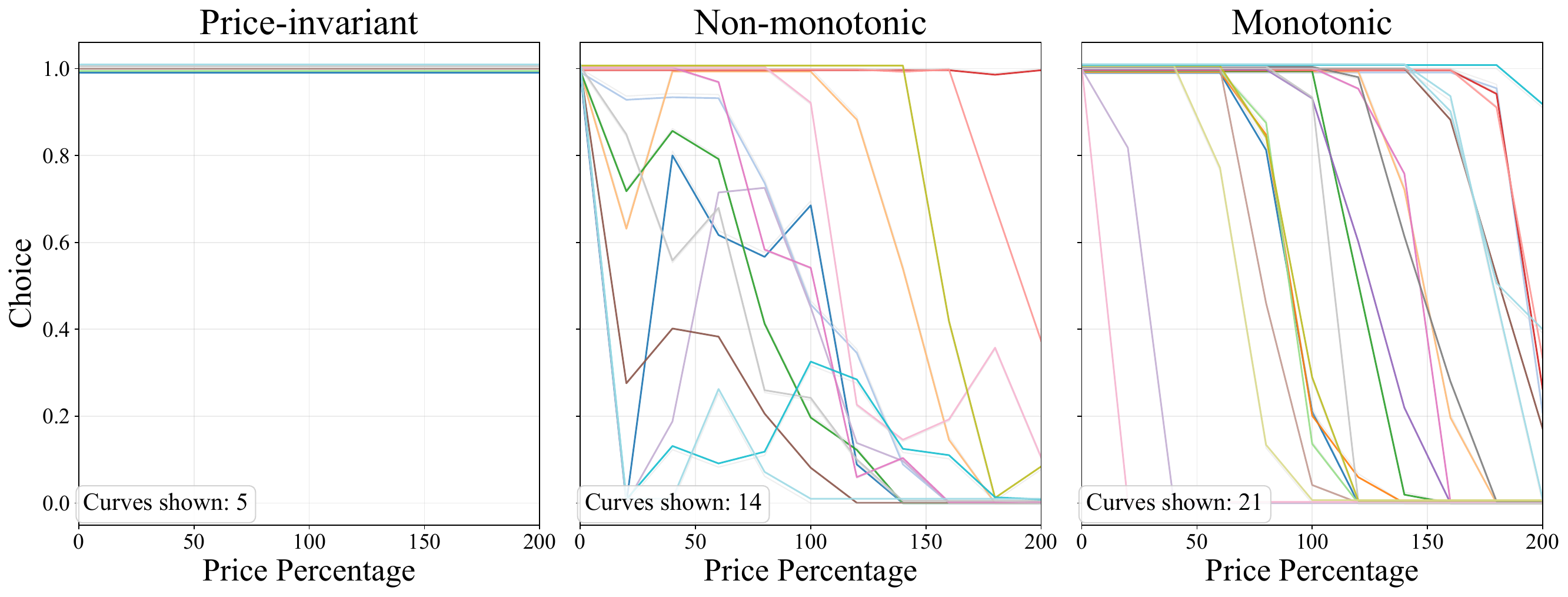}
    \caption{Demand curves categorized into the three different product types according to Llama-3.3-70B at T=1.}
    \label{fig:demand_curve_types_agents_llama-3.3-70B_t1}
\end{figure}

Below, the different product-specific demand curves are included for all models in Figures~\ref{fig:demand_curve_types_agents_gpt4o_t1},  \ref{fig:demand_curve_types_agents_haiku_t1}, and  \ref{fig:demand_curve_types_agents_llama-3.3-70B_t1}

\section{Example Personalization background}\label{app:background}
In this section, an example of a background is provided that is used to generate responses for the personalized results.

\begin{promptbox}
    The following is a description of a person.
    
    The person's demographics are the following...
    Geographic region: South (TX, OK, AR, LA, KY, TN, MS, AL, WV, DC, MD, DE, VA, NC, SC, GA, FL)
    Gender: Male
    Age: 18-29
    Education level: Some college, no degree
    Race: White
    Citizen of the US: Yes
    Marital status: Never been married
    Religion: Protestant
    Religious attendance: Once or twice a month
    Political affiliation: Republican
    Income: \$100,000 or more
    Political views: Conservative
    Household size: 4
    Employment status: Student
\end{promptbox}

\end{document}